\documentclass[11pt]{article}
\usepackage[T1]{fontenc}
\usepackage[utf8]{inputenc}
\usepackage{lmodern}
\usepackage[a4paper,margin=2.5cm]{geometry}
\usepackage{amsmath,amssymb,amsthm}
\usepackage{graphicx}
\usepackage{booktabs,tabularx,multirow,array}
\usepackage{float}
\usepackage[shortlabels]{enumitem}
\usepackage[numbers,sort&compress]{natbib}
\usepackage[hidelinks]{hyperref}

\newcolumntype{C}{>{\centering\arraybackslash}X}
\newcolumntype{L}{>{\raggedright\arraybackslash}X}

\theoremstyle{plain}
\newtheorem{Theorem}{Theorem}
\newtheorem{Lemma}{Lemma}
\newtheorem{Proposition}{Proposition}
\newtheorem{Corollary}{Corollary}
\newtheorem{Conjecture}{Conjecture}
\newtheorem{Assumption}{Assumption}
\theoremstyle{definition}
\newtheorem{Example}{Example}
\newtheorem{Remark}{Remark}

\newcommand{\E}{\mathbb{E}}
\newcommand{\Prob}{\mathbb{P}}
\newcommand{\ind}{\mathbf{1}}
\newcommand{\abar}{\bar{a}}
\newcommand{\up}{u}
\newcommand{\dn}{d}
\newcommand{\KL}{\mathrm{KL}}

\title{The Price of Asking Again: Optimal Clarification by AI Assistants When Unneeded Questions Accumulate Annoyance}
\author{Tammar Shrot\\[2pt]
\small Department of Software Engineering, Shamoon College of Engineering, Ashdod 77245, Israel\\
\small \texttt{tammash@sce.ac.il}\quad ORCID: \href{https://orcid.org/0000-0002-9611-2765}{0000-0002-9611-2765}}
\date{}

\begin{document}
\maketitle

\begin{abstract}
An AI assistant given an underspecified request can ask a clarifying question or act on an assumption. Published rules weigh the value of the answer against a fixed cost per question. We let that cost depend on history: unneeded questions raise a user-annoyance state, which recovers over time and makes later questions costlier. We formulate a Markov decision process with an imperfect ambiguity detector and prove that the optimal rule is the static value-of-information rule plus a state-dependent price of future annoyance. We give the exact loss of any other rule, show that thresholds rise with annoyance when all questions annoy equally or recovery is fast, give an explicit condition under which the static rule suffices, and price a miscalibrated detector in closed form when the cost of a question is constant. An assistant that learns an unknown user tolerance can be locked out, never asking, never learning; we give a necessary and sufficient condition, bound action-gap regret under a stronger one, and show that posterior sampling or passive observations of behavior remove lock-out. On a parameter grid with published benefits and detector error rates and assumed annoyance dynamics, the static rule is within 0.01\% of optimal in 63--84\% of scenarios, and a single policy burdens both tolerant and sensitive users.
\end{abstract}



\section{Introduction}\label{sec:intro}

Requests to AI assistants are often underspecified. A user asks for a failing test to be fixed without saying which behavior is intended, or for a flight to be booked without naming a budget. The assistant then has two options: ask, or proceed on its best guess. Asking helps. On underspecified software-engineering tasks, interaction raised the resolve rate of a strong agent from $40\%$ to $61\%$, against $68\%$ with a complete specification~\cite{vijayvargiya2026ambigswe}. But questions cost the user attention, and not all of them are welcome. Participants in one user study listed questions that were too many or too general among an agent's weaknesses~\cite{sun2026ppp}, and poorly chosen clarifying questions lower satisfaction with a search session~\cite{zou2023benefit}.

Our group has studied when intelligent systems should interrupt people. In CRISP~\cite{shrot2014crisp}, we timed interruptions using what a person is doing and what we know from similar users. AI assistants now raise a different version of this problem. They ask questions before acting, often many times a day, and an unnecessary question can cost more than the interruption itself. Our earlier work taught us that interruptions have different costs for different people and at different moments. Here, we take that idea further: we assume that people remember unnecessary questions, and we want assistants that respect their attention not just in the moment, but over time.

The underlying trade-off is old. Decision theory says to gather information when its expected value exceeds its cost~\cite{howard1966information}, and Horvitz~\cite{horvitz1999mixed} derived probability thresholds for acting, asking, or doing nothing in mixed-initiative interfaces more than twenty-five years ago. Recent work carries the rule over to agents built on large language models (LLMs). The agent estimates the value of information of a candidate question and asks when it exceeds a per-question cost~\cite{dong2026voi,nguyenhien2026revoir}, or it works under a fixed budget of questions~\cite{zhang2026askless}.

What these formulations share is a cost that does not depend on history. It is the same whatever the assistant has already asked, and where it differs between users it is given or configured, not learned. The authors say so themselves. Dong et~al.~\cite{dong2026voi} use a linear cost and call the modeling of human cognitive load an open challenge. Pu et~al.~\cite{pu2026lhaw} name trust erosion from excessive questions as a cost and leave the integration of clarification value and cost into one decision framework to future work. Zhang et~al.~\cite{zhang2026askless} note that a user's valuation of attention is unknown in advance; their budgets are fixed, with adaptive budgets named as a limitation and fatigue left to future work. Nguyen-Hien et~al.~\cite{nguyenhien2026revoir} describe their own value-of-information estimate as myopic.

There is some evidence on how history enters. In a controlled study of clarifying questions in Web search, good questions did not lower session satisfaction. Poor ones did, and the damage lingered: a later good question repaired it only in part~\cite{zou2023benefit}. A deployed notification system tells a similar story from another domain. There, the user state that predicts future engagement is the recent run of opened versus ignored notifications, and a myopic policy sends too many~\cite{obrien2022notification}. We read both findings the same way. What accumulates is not interruption as such, but the effect of interruptions that were not worth the user's attention.

This paper builds a mathematical model of that situation and analyzes it. The idea that accumulated interruptions raise the cost of later ones is not ours: it appears in models of notification fatigue, abandonment, and satiation (Section~\ref{sec:related}). What is new is its analysis for the ask-or-assume decision, with an imperfect ambiguity signal and annoyance that recovers. Tasks arrive in a stream. Each may be ambiguous, and an imperfect detector flags it or does not. The assistant asks or assumes. A question that turns out to be unneeded raises an annoyance state, which then decays geometrically and, while it lasts, makes further questions more costly. A user-specific multiplier scales the cost, and the assistant does not know it. Our contributions are the following.
\begin{enumerate}
\item \textit{Structure.} The optimal rule asks when the expected loss of assuming exceeds the current cost plus a non-negative price of future annoyance, scaled by the probability that the question is unneeded (Proposition~\ref{prop:threshold}). With constant cost this is the published static rule. We also give an exact expression for the excess cost of any other rule (Proposition~\ref{prop:pdl}), from which a necessary and sufficient condition for the static rule to be optimal follows, together with an explicit sufficient condition on the parameters (Corollary~\ref{cor:explicit}). With a constant cost, a budget on the expected discounted number of questions is equivalent to a constant price per question; with annoyance it is not (Proposition~\ref{prop:budget}).
\item \textit{Shape.} For linear cost the value function is concave, and the expected number of questions asked by the optimal rule, suitably discounted, is nonincreasing in the starting annoyance (Theorem~\ref{thm:concave}). This is a statement about counts, not about each state. The stronger pointwise property holds under conditions: thresholds increase with annoyance, so that the rule asks exactly below a cutoff level, whenever all questions are equally likely to annoy and, more generally, under an explicit condition (Theorem~\ref{thm:mono}). A numerical counterexample shows that this can fail otherwise (Example~\ref{ex:counter}).
\item \textit{Miscalibration.} A wrong belief about the detector, or about how common ambiguity is, costs nothing until it flips a decision. After that, with a constant cost of a question, the cost is given in closed form (Proposition~\ref{prop:miscal}); with annoyance it follows from Proposition~\ref{prop:pdl} and is computed numerically.
\item \textit{Learning.} A belief-averaged Bayesian learner of the user's tolerance can be locked out: it never asks and so never learns. We give a necessary and sufficient condition (Theorem~\ref{thm:lockout}) and prove that a cumulative action-gap regret is bounded under the stronger condition that there is a signal under which every type of user is asked at rest (Theorem~\ref{thm:regret}). Two remedies remove lock-out, posterior sampling (Proposition~\ref{prop:ps}) and passive observations of behavior, which turn it into a delay (Proposition~\ref{prop:passive}). We also show what reactions to questions can identify about the annoyance dynamics, and hence what a measurement would have to vary (Proposition~\ref{prop:ident}).
\item \textit{Numerical study.} With benefits of asking, detector error rates, and prevalence taken from published measurements, we map when the price of future annoyance changes decisions and compare the optimal rule with rate limiters. We quantify how a single policy distributes excess cost across user types, and show that a prior built from the population of users helps on average but can lock out a minority.
\end{enumerate}

The paper is a theoretical and computational study, and we want to be clear about its limits. Nobody has measured how annoyance builds up and recovers. We therefore treat the annoyance dynamics through sensitivity analysis and say where a quantitative conclusion depends on them. At a baseline that takes the detector and the benefit of asking from measurements and places the assumed base cost, growth, and recovery in the middle of their ranges, the price of future annoyance does not change a single decision. With half that base cost, the static rule is already $11\%$ worse than the optimum (Section~\ref{sec:when}).

\section{Related Work}\label{sec:related}

\textit{Clarification by LLM agents.} Dong et~al.~\cite{dong2026voi} select the question with the largest value of information net of a fixed cost and stop when no question is worth asking. Nguyen-Hien et~al.~\cite{nguyenhien2026revoir} cast clarification as an assistance game~\cite{hadfieldmenell2016cirl} and estimate a one-step value of information with user-configurable message costs; they also show that an agent should ask less when users can cheaply correct it after it acts. Zhang et~al.~\cite{zhang2026askless} impose a budget of one to three discretionary questions per task and measure a user-attention cost. Sun et~al.~\cite{sun2026ppp} train agents by reinforcement learning to respect stated interaction preferences, with fixed penalties per question. On the measurement side, benchmarks record how often models ask when they should~\cite{vijayvargiya2026ambigswe,pu2026lhaw,wu2025humanevalcomm,sturgeon2025hab}, and systems for code generation detect ambiguity before asking~\cite{mu2024clarifygpt}. Edwards and Schuster~\cite{edwards2026askassume} give a coding agent a separate component that decides when to pause and ask the user about an underspecified issue. One alternative to asking is to state the assumptions that were made~\cite{wu2026assumptionminer}. A recent benchmark scores clarification policies over several turns by their regret against a reference policy and reports interaction cost alongside it~\cite{ta2026regret}. Pranav et~al.~\cite{cherep2026learning} train an assistant to ask about the missing information that matters most when users answer only a few questions, and test it with 76 participants. Wang et~al.~\cite{wang2026attention} formulate as a dynamic program the case of several agents that compete for the attention of one human, who answers one question at a time. Zhang et~al.\ also review each candidate question against the user's earlier answers, which removes redundant questions. That is a use of history, but a different one: in none of these works does the cost of a question rise with the questions already asked, and none learns a user-specific cost.

\textit{Interruption management and proactive agents.} The question of when to interrupt a user predates LLM agents. Horvitz et~al.~\cite{horvitz2004busybody} built personalized models of the cost of interrupting a user from that user's own data, and Boutilier~\cite{boutilier2002pomdp} cast preference elicitation as a partially observable Markov decision process that balances elicitation effort against the quality of the decision. In agent--user collaboration, our earlier work~\cite{shrot2014crisp} decides whether the present moment is a good or a bad time to interrupt from the user's current work state, and shortens the learning period for a new user by drawing on similar users; the cost there is user-specific and learned, but it depends on the momentary state and not on the history of interruptions. More recent surveys and systems for proactive assistance weigh the benefit of an intervention against a fixed intrusiveness term~\cite{tang2026proactive,xie2026pask}. Tang et~al.~\cite{tang2026proactive} give a general constrained partially observable formulation in which cumulative budgets are handled by Lagrange multipliers.

\textit{Notification fatigue.} Industrial notification systems are modeled as sequential decision problems in which sending too much reduces long-run engagement~\cite{obrien2022notification,yuan2022offline}, and reinforcement learning has been used to schedule interruptions for individual users~\cite{ho2020quick}. This literature establishes with field experiments that myopic policies over-interrupt. It is empirical. We are not aware of structural results of the kind given here.

\textit{Abandonment and satiation.} Two theoretical papers are close in spirit. Schmit and Johari~\cite{schmit2018abandonment} study a platform that learns a user's tolerance threshold when crossing it ends the relationship, and show that optimal policies learn only partially. Their model has no recoverable state, although they mention a depleting patience budget as a possible extension. Leqi et~al.~\cite{leqi2021rebounding} study bandits whose rewards fall with repeated exposure and rebound with rest, under linear satiation dynamics of the kind we use for annoyance; rotting~\cite{levine2017rotting} and recharging~\cite{kleinberg2018recharging} bandits are related models in which an arm's reward falls with use or recovers with rest. Their problem is the choice among arms. It has no random outside option and hence no ask-or-assume threshold. Research on alarm systems describes a cry-wolf effect: people who receive repeated false alarms respond less to later ones~\cite{breznitz1984cry}. An unneeded question is the assistant's false alarm, and our annoyance state is a simple model of what such questions leave behind.

\textit{Human evidence.} People ask clarification questions in proportion to expected regret~\cite{tsvilodub2026act}. Interruptions raise stress and frustration even when they cost no time, and individuals differ in this~\cite{mark2008cost}. After answering clarifying questions, users review the response less carefully and accept more erroneous responses~\cite{zheng2026clear}. Table~\ref{tab:position} places this paper among the closest prior work.

\begin{table}[H]
\caption{Position of this paper relative to the closest prior work. ``Fixed'' means the same cost for every question, and ``dynamic'' a cost that depends on the history of interruptions. ``User-specific cost'' says whether the cost differs between users and, if so, where it comes from. ``Cost learned'' says whether it is estimated from behavior. The entries summarize how each work treats the cost of an interruption and nothing else.\label{tab:position}}
\begin{tabularx}{\textwidth}{>{\raggedright\arraybackslash}p{3.7cm}CCCC}
\toprule
\textbf{Work} & \textbf{Cost of Asking} & \textbf{User-Specific Cost} & \textbf{Cost Learned} & \textbf{Structural Theory}\\
\midrule
Value of information~\cite{dong2026voi} & fixed & no & no & no\\
Assistance game~\cite{nguyenhien2026revoir} & fixed, configurable & given & no & one-step\\
Interruption budgets~\cite{zhang2026askless} & fixed budget & noted & no & no\\
Personalized agents~\cite{sun2026ppp} & fixed penalties & stated & no & no\\
Interruption timing~\cite{shrot2014crisp} & depends on work state & yes & from similar users & no\\
Proactive agents~\cite{tang2026proactive,xie2026pask} & fixed & profile & no & one-step\\
Notifications~\cite{obrien2022notification,yuan2022offline} & dynamic & no & from data & no\\
Abandonment~\cite{schmit2018abandonment} & hard threshold & yes & yes & yes\\
Satiation bandits~\cite{leqi2021rebounding} & dynamic & no & yes & yes\\
This paper & dynamic & yes & among known types & yes\\
\bottomrule
\end{tabularx}
\end{table}

\section{Model}\label{sec:model}

\begin{figure}[H]
\includegraphics[width=0.98\textwidth]{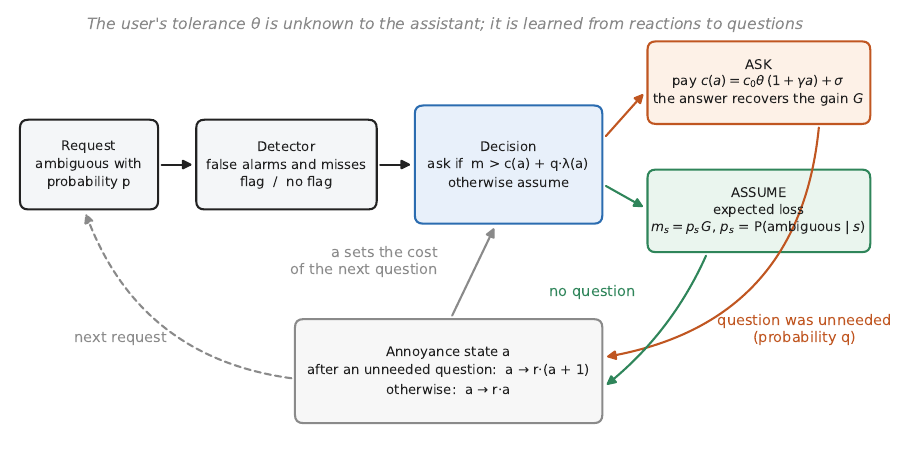}
\caption{The model. A request is ambiguous with probability $p$; a detector produces a flag or no flag; the assistant asks or assumes; a question that was unneeded raises the annoyance state $a$, which otherwise decays and which sets the cost of the next question.\label{fig:system}}
\end{figure}

We model the situation as a Markov decision process (MDP). Figure~\ref{fig:system} gives an overview. Throughout, $\Prob$ and $\E$ denote probability and expectation, $\ind\{\cdot\}$ is the indicator function, equal to 1 if the event in braces occurs and to 0 otherwise, and $x^+=\max\{x,0\}$ is the positive part of a number $x$. The pieces of the model are as follows.

\textit{Tasks and detector.} Tasks arrive one per period, $t=0,1,2,\dots$ Each is ambiguous with probability $p$, independently; we call $p$ the \emph{prevalence} of ambiguity, that is, the share of requests that are ambiguous. Before deciding, the assistant observes the output of an ambiguity detector, which we call the \emph{signal}. The signal $s$ takes values in a finite set $S$, with probabilities $P_s>0$. In the applications $S=\{\text{flag},\text{no flag}\}$, and the detector has false-alarm rate $f$ (it flags an unambiguous task with probability $f$) and miss rate $n$ (it fails to flag an ambiguous task with probability $n$); the theory allows more than two signals, for example several confidence levels. Let $p_s=\Prob(\text{ambiguous}\mid s)$. By Bayes' rule,
\begin{equation*}
P_{\text{flag}}=p(1-n)+(1-p)f,\qquad p_{\text{flag}}=\frac{p(1-n)}{P_{\text{flag}}},\qquad p_{\text{no flag}}=\frac{pn}{1-P_{\text{flag}}}.
\end{equation*}

\textit{Actions and losses.} The assistant either \emph{assumes}, acting on its most plausible reading, or \emph{asks} one clarifying question and then acts. A question is \emph{unneeded} if the task was not ambiguous. A solved task is worth 1, so costs are measured in units of a solved task. On an ambiguous task the assistant succeeds with probability $\psi_0$ if it assumes and $\psi_1$ if it asks; the gain from asking is $G=\psi_1-\psi_0$, so $G\in(0,1-\psi_0]\subseteq(0,1]$, and $G=1$ only if assuming always fails and asking always succeeds. On an unambiguous task both actions succeed with the same probability. Given signal $s$, the task is ambiguous with probability $p_s$, and only then does assuming lose; the expected loss of assuming relative to asking is therefore
\begin{equation}\label{eq:loss}
m_s=p_s\,G .
\end{equation}
This loss does not include the cost of the question itself, which enters separately below. Failures that occur under both actions are left out: the probability of failure is $F_s+m_s$ if the assistant assumes and $F_s$ if it asks, where $F_s=p_s(1-\psi_1)+(1-p_s)(1-\psi_u)$ and $\psi_u$ is the probability of success on an unambiguous task. Since $F_s$ does not depend on the action, it adds the same constant to the cost of every rule. The loss $m_s$ is the value of information of the question in the sense of~\cite{howard1966information}: what the answer is worth before the cost of asking is paid.

\textit{Annoyance.} The user has an annoyance level $a\ge0$, which starts at $a_0$. Let $\xi_t=1$ if a question is asked at time $t$ and raises annoyance, and $\xi_t=0$ otherwise. In each period the annoyance from that period's question is added first, and then the whole level decays by a factor $r\in(0,1)$:
\begin{equation*}
a_{t+1}=r\,(a_t+\xi_t).
\end{equation*}
We call $r$ the \emph{retention}: the share of annoyance that remains after a task. High retention means slow recovery; with $r=0.9$, annoyance halves in about 6.6 tasks. We write the two possible moves as $\up(a)=r(a+1)$ (``up'', after a question that annoys) and $\dn(a)=ra$ (``down'', otherwise). The down move applies when the assistant assumes, when it asks a needed question, and when a question happens not to annoy. A question asked under signal $s$ raises annoyance with probability $q_s\in[0,1]$, which does not depend on $a$; the assistant decides before it knows whether the question is needed, so from its point of view the move is random. This paper focuses on the case in which only unneeded questions annoy, $q_s=1-p_s$, which is the reading of the evidence given in Section~\ref{sec:intro}; it is a modeling choice (Section~\ref{sec:discussion}). We also analyze the case $q_s\equiv1$, in which every question annoys, and the theory allows any $q_s$. Annoyance cannot exceed $\abar=r/(1-r)$. Each annoying question adds at most $r$ to the level, and decay removes $(1-r)a$; the two balance at $a=\abar$, which is the level reached by a user who is annoyed in every period, since $\up(\abar)=\abar$. Hence if $a_0\in X=[0,\abar]$ the level stays in $X$; the bar marks this upper bound.

\textit{Cost of a question.} A question asked at annoyance level $a$ costs
\begin{equation*}
c(a)=c_0\,\theta\,\varphi(a)+\sigma .
\end{equation*}
Here $c_0>0$ is the base cost of a question to a typical user at rest, in units of a solved task, and $\theta>0$ is the user's cost multiplier: a tolerant user has small $\theta$, a sensitive user large $\theta$. The \emph{amplification} $\varphi$ says how many times more a question costs at level $a$ than at rest; it is nondecreasing with $\varphi(0)=1$. The default is linear, $\varphi(a)=1+\gamma a$, where the growth rate $\gamma>0$ is the increase in cost per unit of annoyance, as a share of the cost at rest. Other shapes, such as a cost that starts to rise only after some annoyance has built up, appear in Section~\ref{sec:numerics} and Appendix~\ref{sec:checks}. Because $\theta$ multiplies $\varphi(a)$, a sensitive user both pays more at rest and is affected more by annoyance; this is an assumption. The constant $\sigma\ge0$, the \emph{scrutiny penalty}, is a fixed extra cost of a question: after answering a clarifying question, users check the response less carefully~\cite{zheng2026clear}. We take it to be the same for all users.

\textit{Objective.} A \emph{rule} (or policy; we use the two words interchangeably) chooses in each period whether to ask, using everything observed so far; it may depend on the whole history and may randomize. Let $J_\pi(a_0)$ be the expected discounted cost of rule $\pi$ from level $a_0$, where the cost in period $t$ is weighted by $\beta^t$ with discount factor $\beta\in(0,1)$. One reading of $\beta$ is that the working session continues after each task with probability $\beta$, so that a session lasts $1/(1-\beta)$ tasks on average, 100 tasks for $\beta=0.99$. The product $\beta r$ is the rate at which the effect of a question on future costs fades: through the decay of annoyance and through discounting. The optimal value $W(a)=\inf_\pi J_\pi(a)$ is a cost to be minimized, although the standard term is ``value''. It is measured before the signal of the current task is seen, and it satisfies the Bellman equation
\begin{equation}\label{eq:bellman}
W(a)=\sum_{s\in S}P_s\,\min\Big\{c(a)+\beta\big[q_sW(\up(a))+(1-q_s)W(\dn(a))\big],\;\; m_s+\beta W(\dn(a))\Big\}.
\end{equation}
In words: for each signal the assistant compares two actions. Asking costs $c(a)$ now; with probability $q_s$ the level moves up, otherwise down, and from the next period on the assistant again acts optimally. Assuming costs the expected loss $m_s$ now and the level moves down. The cheaper of the two is chosen, and the result is averaged over the signals.

\textit{Information.} The assistant knows $r$, $\varphi$ (including $\gamma$), $c_0$, $\sigma$, $\beta$, the signal distribution (equivalently $p$, $f$, and $n$), $q_s$, and $G$. After a question, the answer reveals whether the task was ambiguous. When $q_s=1-p_s$ or $q_s\equiv1$ this determines $\xi_t$; in general we assume that $\xi_t$ is also observed. Either way the assistant can compute the level from the history. It also knows $\theta$ in Section~\ref{sec:structure} and in Section~\ref{sec:numerics} except Sections~\ref{sub_sec:learning} and~\ref{sec:burden}. Section~\ref{sec:learning} drops this assumption, and Proposition~\ref{prop:ident} asks what can be learned about $\gamma$ and $r$. Proposition~\ref{prop:miscal} considers wrong beliefs about $p$, $f$, and $n$.

\textit{Scope.} The model is deliberately small. There is one question per task, answers are correct, tasks are independent, annoyance has a single dimension, and recovery is deterministic at a rate common to all users. What it describes is a working session with many small requests. This differs from the within-task setting of~\cite{dong2026voi,zhang2026askless}, where several questions may be asked about one task. We also leave aside the choice of moment at which to interrupt within a task.

\textit{Terms.} How annoyance grows with unneeded questions and how it recovers ($\gamma$, $r$, and the form of recovery) we call the \emph{annoyance dynamics}. We call the special case in which the cost of a question does not depend on annoyance the \emph{static case}, and the general model the \emph{dynamic model}. In the static case the static rule of Section~\ref{sec:structure} is optimal (Corollary~\ref{cor:basic}(b)).

\textit{Running example.} Sections~\ref{sec:structure} and~\ref{sec:learning} illustrate the results with one baseline. Its detector, prevalence, and benefit of asking are measured values: a detector with false-alarm rate $f=0.03$ and miss rate $n=0.18$ and a benefit $G=0.21$, both for Claude Sonnet~4 with a strong prompt~\cite{vijayvargiya2026ambigswe}, and a prevalence $p=0.33$ from human labels on another benchmark~\cite{mu2024clarifygpt}. The cost of a question and the annoyance dynamics are assumed and set to middle values of the ranges studied in Section~\ref{sec:numerics}: $c_0\theta=0.02$, so that a question costs 2\% of a solved task; $\gamma=0.25$, so that four units of annoyance double the cost of a question; and $r=0.9$, so that annoyance halves in about 6.6 tasks. The discount factor is $\beta=0.99$. These values give $m_{\text{flag}}=0.196$ and $m_{\text{no flag}}=0.018$, and 7\% of the questions asked on a flag are unneeded. Section~\ref{sec:numerics} gives the sources in detail and varies every value.

\section{Structure of the Optimal Rule}\label{sec:structure}

For a bounded function $V$ on $X$, a guess of the future cost from each level, let
\begin{equation*}
(\mathcal{T}V)(a)=\sum_{s\in S}P_s\,\min\Big\{c(a)+\beta\big[q_sV(\up(a))+(1-q_s)V(\dn(a))\big],\;\; m_s+\beta V(\dn(a))\Big\}.
\end{equation*}
The operator $\mathcal{T}$ performs one step of the Bellman equation: it finds the best action now when the future cost is taken to be $V$. On bounded functions with the supremum norm, $\mathcal{T}$ is a contraction with modulus $\beta$: for any two guesses, $\sup_a|\mathcal{T}V(a)-\mathcal{T}V'(a)|\le\beta\sup_a|V(a)-V'(a)|$, because the costs of the current period are the same for both guesses and only the discounted future part differs. By the Banach fixed-point theorem, $\mathcal{T}$ has a unique fixed point, which is reached by applying $\mathcal{T}$ repeatedly from any starting guess, and this fixed point is the optimal value $W$~\cite{puterman2014markov}. The Bellman equation therefore has a solution, the solution is unique, and it can be computed. Boundedness holds because the level stays in $X$, so the cost of a question is bounded.

\begin{Lemma}[Monotone value]\label{lem:monotone}
If $c$ is nondecreasing, then $W$ is nondecreasing on $X$. If $c$ is also continuous, then $W$ is continuous.
\end{Lemma}

In words, a more annoyed user is never cheaper to serve. In the model $c$ is always nondecreasing, because $\varphi$ is; the lemma is stated for a general cost because Appendix~\ref{app:capped} and other cost shapes use it.

\begin{proof}
Let $\mathcal{M}$ be the set of bounded nondecreasing functions on $X$; it is closed under uniform limits, that is, a uniform limit of such functions is again such a function. We show that $\mathcal{T}$ maps $\mathcal{M}$ into itself. Let $V\in\mathcal{M}$ and $a\le a'$. Then $c(a)\le c(a')$, and since $\up$ and $\dn$ are increasing, $V(\up(a))\le V(\up(a'))$ and $V(\dn(a))\le V(\dn(a'))$; here we use that $q_s$ does not depend on $a$. Both arguments of the minimum in Equation~\eqref{eq:bellman} are therefore nondecreasing in $a$, hence so are the minimum and the weighted sum over $s$, and $\mathcal{T}V\in\mathcal{M}$. Let $\mathcal{T}^i0$ denote the function obtained by applying $\mathcal{T}$ $i$ times to the zero function; it is the optimal cost of the problem with $i$ periods. Each $\mathcal{T}^i0$ lies in $\mathcal{M}$, and $\mathcal{T}^i0\to W$ uniformly by the contraction property, so $W\in\mathcal{M}$. For continuity the same argument applies to bounded continuous functions: if $c$ is continuous, then $\mathcal{T}$ maps continuous functions to continuous functions, because $\up$ and $\dn$ are continuous and the minimum of two continuous functions is continuous.
\end{proof}

\begin{Proposition}[Threshold decomposition]\label{prop:threshold}
Let $\lambda(a)=\beta\,[W(\up(a))-W(\dn(a))]$, the \emph{price of future annoyance}. Then $\lambda(a)\ge 0$. Let
\begin{equation}\label{eq:threshold}
\tau_s(a):=c(a)+q_s\,\lambda(a).
\end{equation}
In state $a$ under signal $s$, asking is the unique optimal action if $m_s>\tau_s(a)$, assuming is the unique optimal action if $m_s<\tau_s(a)$, and both actions are optimal if $m_s=\tau_s(a)$.
\end{Proposition}

The price $\lambda(a)$ is the extra future cost if the question asked now annoys the user, compared with the case in which it does not. The threshold $\tau_s(a)$ is the cost of the question now plus the expected extra future cost, $q_s\lambda(a)$.

\begin{proof}
Asking is strictly better than assuming if and only if
\begin{equation*}
c(a)+\beta[q_sW(\up(a))+(1-q_s)W(\dn(a))]<m_s+\beta W(\dn(a)).
\end{equation*}
Subtracting $\beta W(\dn(a))$, which appears on both sides, leaves
\begin{equation*}
c(a)+q_s\beta[W(\up(a))-W(\dn(a))]<m_s,
\end{equation*}
that is, $m_s>\tau_s(a)$. The reverse inequality and equality are treated in the same way. Since $\up(a)\ge\dn(a)$ and $W$ is nondecreasing (Lemma~\ref{lem:monotone}), $\lambda(a)\ge0$.
\end{proof}

At a tie we let the assistant assume. With this convention the optimal rule is ``ask if and only if $m_s>\tau_s(a)$'', and we refer to it in this form from here on; the convention changes no cost. The decomposition itself is a direct consequence of the Bellman equation. Its use is that it organizes what follows. The price $\lambda$ is defined through $W$ and has no closed form; for a given user it is computed once, offline, by solving the Bellman equation numerically (Section~\ref{sec:numerics}).

We call the rule ``ask if and only if $m_s>c(a)$'' the \emph{static rule}: it is the value-of-information rule of~\cite{howard1966information,horvitz1999mixed,dong2026voi} evaluated at the current cost. The optimal rule differs from it only by the price of future annoyance, weighted by the probability $q_s$ that the question annoys.

\begin{Corollary}[Consequences of the decomposition]\label{cor:basic}
\begin{enumerate}[label=(\alph*)]
\item In the same state and under the same signal, every question asked by the optimal rule is also asked by the static rule.
\item If $c$ is constant, then $\lambda\equiv0$ and the static rule is optimal.
\item If $q_s=0$, then $\tau_s(a)=c(a)$. When only unneeded questions annoy, $q_s=0$ means $p_s=1$: the question is certainly needed.
\item No question is asked under signal $s$ in any state with $c(a)\ge m_s$.
\end{enumerate}
\end{Corollary}

\begin{proof}
Since $q_s\ge0$ and $\lambda\ge0$ (Proposition~\ref{prop:threshold}), Equation~\eqref{eq:threshold} gives $\tau_s\ge c$. (a) If the optimal rule asks, then $m_s>\tau_s(a)\ge c(a)$, so the static rule asks too. (c) With $q_s=0$ the second term of $\tau_s$ vanishes. (d) If $c(a)\ge m_s$, then $\tau_s(a)\ge m_s$, and at a tie the assistant assumes by convention. (b) If $c$ is constant, then $\mathcal{T}$ maps constant functions to constant functions, and on constant functions it is again a contraction; so it has a constant fixed point, which by uniqueness is $W$. Then $W(\up(a))=W(\dn(a))$ and $\lambda\equiv0$.
\end{proof}

Part (a) compares the two rules state by state. Along their own paths they visit different levels, so the optimal rule need not ask fewer questions in total. Part (b) recovers the published static rule as the special case without annoyance growth. By part (c), a question that is certain to be needed carries no price beyond its cost, however annoyed the user already is.

\subsection{Exact Cost of Other Rules}

Any rule other than the optimal one, such as the static rule, a rate limit, a learner, or an assistant with wrong beliefs about its detector, pays an excess cost. The next result gives it exactly. Let $Q(a,s,x)$ be the expected discounted cost of taking action $x\in\{\text{ask},\text{assume}\}$ at level $a$ under signal $s$ and acting optimally from the next period on, so that $W(a)=\sum_sP_s\min_xQ(a,s,x)$. By Proposition~\ref{prop:threshold}, $Q(a,s,\text{ask})-Q(a,s,\text{assume})=\tau_s(a)-m_s$.

\begin{Proposition}[Excess cost]\label{prop:pdl}
Let $\pi$ be any rule, possibly depending on the history and possibly randomized, with expected discounted cost $J_\pi(a_0)$ from level $a_0$, and let $(a_t,s_t)$ be the levels and signals when $\pi$ is followed. Then
\begin{equation}\label{eq:pdl}
J_\pi(a_0)-W(a_0)=\E\sum_{t\ge0}\beta^t\,\big|m_{s_t}-\tau_{s_t}(a_t)\big|\;\ind\{\text{the action of }\pi\text{ at time }t\text{ is not optimal at }(a_t,s_t)\}.
\end{equation}
For the static rule, the indicator equals $\ind\{c(a_t)<m_{s_t}\le\tau_{s_t}(a_t)\}$.
\end{Proposition}

In words, every action that differs from what the optimal rule would do in the same level and under the same signal costs exactly its distance from indifference, $|m_s-\tau_s(a)|$. The comparison is made along the path of $\pi$ itself, not along the path the optimal rule would have taken. A mistake made when the two actions are nearly equally good costs almost nothing, and at a tie, $m_s=\tau_s(a)$, it costs nothing, so the tie convention does not matter.

\begin{proof}
Let $k_t$ be the cost incurred at time $t$ under $\pi$: the cost of the question if $\pi$ asks, and the realized loss if it assumes; its conditional mean is $c(a_t)$ or $m_{s_t}$. Let $x_t$ be the action of $\pi$ at time $t$. We first write the excess cost as a telescoping sum:
\begin{equation*}
J_\pi(a_0)-W(a_0)=\E\sum_{t\ge0}\beta^t\,\big[k_t+\beta W(a_{t+1})-W(a_t)\big].
\end{equation*}
When the brackets are expanded, each value $W(a_t)$ with $t\ge1$ appears once with a plus sign and once with a minus sign, so the sum collapses to $\sum_t\beta^tk_t-W(a_0)$; the remaining tail $\beta^tW(a_t)$ tends to zero because $W$ is bounded and $\beta<1$. Next we take expectations term by term. Let $H_t$ be the history before time $t$. Given $H_t$, the signal $s_t$, and the action $x_t$, the next level depends only on $(a_t,s_t,x_t)$, so
\begin{equation*}
\E[k_t+\beta W(a_{t+1})\mid H_t,s_t,x_t]=Q(a_t,s_t,x_t).
\end{equation*}
Because $s_t$ is independent of the past, $\E[W(a_t)\mid H_t]=\sum_sP_s\min_xQ(a_t,s,x)$, which equals $\E[\min_xQ(a_t,s_t,x)\mid H_t]$. Each term of the sum is thus $\E[Q(a_t,s_t,x_t)-\min_xQ(a_t,s_t,x)]$: the extra cost of the action taken over the best action in the same level and under the same signal. By Proposition~\ref{prop:threshold} this is $|m_{s_t}-\tau_{s_t}(a_t)|$ when $x_t$ is not optimal and zero otherwise. Finally, since $\tau_s\ge c$, the static rule and the optimal rule can disagree only when the static rule asks and the optimal rule assumes, which happens exactly when $c(a_t)<m_{s_t}\le\tau_{s_t}(a_t)$.
\end{proof}

Proposition~\ref{prop:pdl} is the performance-difference lemma~\cite{kakade2002approximately} with the optimal rule as the reference rule. The lemma writes the excess cost of a rule as the discounted sum, along its own path, of the extra cost of each action it takes relative to the best action; Proposition~\ref{prop:threshold} gives this extra cost explicitly, as $|m_s-\tau_s(a)|$.

\begin{Corollary}[When the static rule is optimal]\label{cor:band}
The static rule is optimal from $a_0$, that is, $J_{\text{static}}(a_0)=W(a_0)$, if and only if, along its own path, the event $c(a_t)<m_{s_t}<\tau_{s_t}(a_t)$ has probability zero for every $t$.
\end{Corollary}

\begin{proof}
All terms in Equation~\eqref{eq:pdl} are non-negative, so the sum is zero if and only if every term is zero with probability one. For the static rule a term is positive exactly when $c(a_t)<m_{s_t}<\tau_{s_t}(a_t)$; the case $m_{s_t}=\tau_{s_t}(a_t)$, allowed in Proposition~\ref{prop:pdl}, contributes zero.
\end{proof}

In words, the static rule goes wrong only when the loss of assuming falls in the band between the cost of a question and the threshold: there the static rule asks and the optimal rule assumes. If the static rule never enters this band, it is optimal.

\begin{figure}[H]
\includegraphics[width=0.98\textwidth]{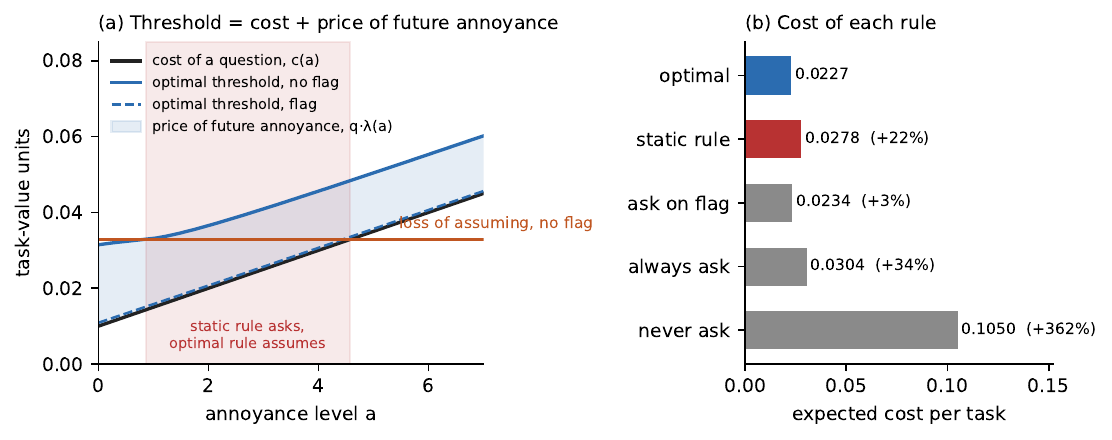}
\caption{Threshold decomposition in an illustrative scenario ($p=0.5$, detector with false-alarm rate 0.03 and miss rate 0.18, $G=0.21$, $c_0\theta=0.01$, $\gamma=0.5$, $r=0.9$, $\beta=0.99$, only unneeded questions annoy). (\textbf{a}) Cost $c(a)$ and optimal thresholds, for annoyance up to 7 (the largest level is $\bar a=9$). For unflagged tasks the loss of assuming lies between the cost and the threshold over a range of levels: the static rule asks there and the optimal rule assumes. The shaded price of future annoyance is that of unflagged tasks; on a flag a question is rarely unneeded ($q_{\text{flag}}\approx0.035$), so its threshold almost coincides with the cost. The loss of assuming on a flag, 0.203, lies above the plotted range. (\textbf{b}) Expected cost per task of five rules. The scenario was selected to show the effect; in the running example of Section~\ref{sec:model} the static rule is optimal.\label{fig:threshold}}
\end{figure}

Figure~\ref{fig:threshold} illustrates Proposition~\ref{prop:threshold} and Corollary~\ref{cor:band}. The scenario was chosen so that the price changes the decision; in many scenarios it does not (Section~\ref{sec:numerics}). Here half of all tasks are ambiguous and the detector misses $18\%$ of them, so an unflagged task is still ambiguous with probability 0.16. At rest a question on such a task looks worth asking: the loss of assuming, 0.033, is more than three times the cost of 0.010. The static rule keeps asking on unflagged tasks until annoyance reaches 4.6, the optimal rule only until about 0.85. We average over time with the same discount weights as costs, normalized to sum to one, starting at rest (Section~\ref{sec:numerics}). In this average the static rule asks 93 questions per 100 tasks, 44 of them unneeded, and its average annoyance is 3.6; at that level every question, including the needed ones on flagged tasks, costs 2.8 times as much as at rest. The optimal rule asks 57 questions, 13 of them unneeded, and its average annoyance is 1.1. The static rule costs $22\%$ more, or 0.005 per task: one solved task in two hundred. Panel (b) also shows that the simple rule ``ask on every flag'', which ignores annoyance, is within $3\%$ of the optimum here, much closer than the static rule; Section~\ref{sec:numerics} returns to this point.

\subsection{Concavity, Monotone Asking, and Cutoff Form}

\begin{Theorem}[Concavity]\label{thm:concave}
Let the cost be linear, $c(a)=\kappa(1+\gamma a)+\sigma$ with $\kappa=c_0\theta$.
\begin{enumerate}[label=(\alph*)]
\item $W$ is concave and Lipschitz continuous with constant $\kappa \gamma/(1-\beta r)$; that is, its slope is at most $\kappa\gamma/(1-\beta r)$.
\item For a rule $\pi$, let $N_{\beta r}(\pi)=\E\sum_{t\ge0}(\beta r)^t\,\ind\{\pi\text{ asks at }t\}$ be its number of questions, each weighted by $(\beta r)^t$, the extent to which the starting annoyance still affects the cost of a question at time $t$. If $\pi_a$ is optimal from $a$ and $\pi_{a'}$ is optimal from $a'>a$, then $N_{\beta r}(\pi_a)\ge N_{\beta r}(\pi_{a'})$. Here $\pi_a$ denotes the history-dependent rule that reproduces, as a function of the signals and answers, the decisions of the optimal rule started from $a$.
\end{enumerate}
\end{Theorem}

The intuition for (a) is that annoyance raises costs only through the questions that are still asked; the losses of assuming do not depend on it. One more unit of annoyance therefore costs $\kappa\gamma$ times the discounted number of questions still to come. A more annoyed user is asked fewer questions, so a further unit of annoyance costs less, and the value rises ever more slowly. In the extreme, a user so annoyed that the assistant never asks has a flat value, $\sum_sP_sm_s/(1-\beta)$. The bound on the slope has a simple source: one unit of annoyance now raises the cost of a question at time $t$ by $\kappa\gamma r^t$, and even if a question is asked in every period, the discounted sum of these increases is $\sum_t(\beta r)^t\kappa\gamma=\kappa\gamma/(1-\beta r)$.

\begin{proof}
(a) Consider a rule $\pi$ whose decisions depend on the history of signals and answers (and of $\xi_t$, when it is observed separately) but not on $a_0$. By the law of motion of Section~\ref{sec:model}, $a_t=r^ta_0+\sum_{j<t}r^{t-j}\xi_j$: the starting level only adds a layer $r^ta_0$ that decays and changes no decision. Because the decisions do not depend on $a_0$ and $q_s$ does not depend on the level, the joint law of the $\xi_j$ and of the decisions does not depend on $a_0$ either. A question at time $t$ costs $\kappa(1+\gamma a_t)+\sigma$, which is affine in $a_0$. Therefore $J_\pi(a_0)=\alpha_\pi+\kappa \gamma\,N_{\beta r}(\pi)\,a_0$ for a constant $\alpha_\pi$: the cost of the rule is a straight line in $a_0$, with slope in $[0,\kappa \gamma/(1-\beta r)]$. Since the level is a function of $a_0$ and the history, every level-dependent rule started at a given $a_0$ coincides with such a history-dependent rule, so $W(a_0)=\inf_\pi J_\pi(a_0)$: $W$ is the lower envelope of these lines. It remains to show that such an envelope is concave with bounded slope. Let $x<z<y$ with $z=vx+(1-v)y$, and let $\pi$ be optimal at $z$. Its line $L$ touches $W$ at $z$ and lies on or above $W$ elsewhere, so $W(z)=L(z)=vL(x)+(1-v)L(y)\ge vW(x)+(1-v)W(y)$, which is concavity. For the slope, let $x<y$. With $\pi$ optimal at $x$, $W(y)-W(x)\le L(y)-L(x)\le\kappa\gamma(y-x)/(1-\beta r)$; with $\pi'$ optimal at $y$ and its line $L'$, $W(y)-W(x)\ge L'(y)-L'(x)\ge0$.

(b) Each of the two rules is best from its own starting level: $J_{\pi_a}(a)\le J_{\pi_{a'}}(a)$ and $J_{\pi_{a'}}(a')\le J_{\pi_a}(a')$. Both rules are history-dependent rules that do not depend on the starting level, so their costs are the straight lines of part (a). Adding the two inequalities, the constants $\alpha_\pi$ cancel and $\kappa \gamma\,(N_{\beta r}(\pi_a)-N_{\beta r}(\pi_{a'}))(a-a')\le0$ remains. Since $a<a'$, $N_{\beta r}(\pi_a)\ge N_{\beta r}(\pi_{a'})$.
\end{proof}

Concavity also holds for any concave nondecreasing cost, by the same argument. The bound on the slope does not: it needs a cost whose slope is bounded (a Lipschitz cost), and then holds with the largest slope of $c$ in place of $\kappa \gamma$. With $c(a)=c_0+\sqrt a$, for instance, the value function can behave like $\sqrt a$ near zero. Part (b) says that the number of questions under the optimal rule, discounted at the rate $\beta r$ at which their effect on later costs fades, is nonincreasing in the starting annoyance. This is a statement about counts, not about each level; Theorem~\ref{thm:mono} below gives conditions for the stronger statement.

Part (a) also bounds the price of future annoyance, which turns Corollary~\ref{cor:band} into a condition on the parameters alone.

\begin{Corollary}[An explicit sufficient condition]\label{cor:explicit}
Let the cost be linear as in Theorem~\ref{thm:concave}, let $\bar\lambda=\beta r\kappa \gamma/(1-\beta r)$, and recall that $\bar a=r/(1-r)$. Then $\lambda(a)\le\bar\lambda$ for all $a$, and the static rule is optimal from every starting level if, for every signal $s$, either $m_s\le c(0)$ or $m_s\ge c(\bar a)+q_s\bar\lambda$.
\end{Corollary}

\begin{proof}
The two levels in $\lambda(a)=\beta[W(\up(a))-W(\dn(a))]$ are always $\up(a)-\dn(a)=r$ apart, and by Theorem~\ref{thm:concave}(a) the slope of $W$ is at most $\kappa\gamma/(1-\beta r)$. Hence $\lambda(a)\le\beta\cdot r\cdot\kappa\gamma/(1-\beta r)=\bar\lambda$, so $\tau_s(a)\le c(a)+q_s\bar\lambda$. The band of Corollary~\ref{cor:band} at level $a$ therefore lies inside $(c(a),c(a)+q_s\bar\lambda)$. Since $c$ is increasing, these intervals for $a\in X$ all lie inside $(c(0),c(\bar a)+q_s\bar\lambda)$. Under the stated condition $m_s$ lies outside this interval for every signal, so the event of Corollary~\ref{cor:band} is empty.
\end{proof}

In words, every loss of assuming must lie below the cost of a question at rest, so that the question is never worth asking, or above the cost at the highest annoyance level plus the bound on the price, so that it is always worth asking. Only signals in between can make the static rule wrong. The value of the condition is that it can be checked from the parameters alone, before the Bellman equation is solved. In the running example it holds for both signals: on a flag, $m=0.196$ lies above $c(\bar a)+q\bar\lambda=0.068$, and without a flag, $m=0.018$ lies below $c(0)=0.020$. The condition is conservative for three reasons: it covers every level in $X$, including levels the static rule never reaches; it uses the worst-case bound on the price, which is attained only if a question is asked in every period; and it treats all levels as one interval. Section~\ref{sec:numerics} reports how much of the grid it covers.

We say that the optimal rule has \emph{cutoff form} for signal $s$ if it asks under $s$ exactly in the levels below some $a_s^*\in[0,\infty]$; $a_s^*=0$ means that it never asks under $s$, and $a_s^*>\bar a$ that it always asks. Because $m_s$ does not depend on the level, Equation~\eqref{eq:threshold} gives cutoff form whenever $\tau_s$ is nondecreasing: once the threshold has risen above the loss, it stays above.

Cutoff form is not automatic. The threshold $\tau_s(a)=c(a)+q_s\lambda(a)$ has two parts that move in opposite directions. The cost of a question rises with annoyance. The price of future annoyance can fall: it is an increase of the concave function $W$ over an interval of fixed length $r$, and such increases shrink as the interval moves to the right. If the price falls faster than the cost rises, the rule can assume at rest, ask at moderate annoyance, and assume again when annoyance is high (Example~\ref{ex:counter}). The next theorem gives conditions under which the rising cost wins.

\begin{Theorem}[Monotone thresholds]\label{thm:mono}
Let the cost be linear, $c(a)=\kappa(1+\gamma a)+\sigma$.
\begin{enumerate}[label=(\alph*)]
\item If $q_s=q$ for all $s$, then for all $a<a'$ the common threshold satisfies $\tau(a')-\tau(a)\ge(1-\beta r)\,\kappa \gamma\,(a'-a)$. The optimal rule has cutoff form for every signal and every $r\in(0,1)$.
\item In general, let $\bar q=\max_sq_s$ be the largest and $q_{\mathrm{av}}=\sum_sP_sq_s$ the average probability that a question annoys. If $\beta r\,(1+\bar q-q_{\mathrm{av}})\le1$, then every $\tau_s$ is nondecreasing and the optimal rule has cutoff form for every signal.
\item For a single signal $s$, if $\beta r\,(1+q_s)\le1$, then $\tau_s$ is nondecreasing and the optimal rule has cutoff form for that signal.
\end{enumerate}
\end{Theorem}

In (a) the threshold rises at least at the fraction $1-\beta r$ of the rate at which the cost rises: the price of future annoyance can fall, but by at most $\beta r\kappa\gamma$ per unit of annoyance, while the cost rises by $\kappa\gamma$. In the every-question variant of the running example, the cost rises by $0.005$ per unit of annoyance and the threshold by at least $0.00055$. In (b), $\bar q-q_{\mathrm{av}}$ measures how unequal the signals are in their probability of annoying. When they are all equal the condition reads $\beta r\le1$, which always holds, so (b) contains the monotonicity of (a); what (a) adds is the lower bound on the slope. The more unequal the signals, the faster recovery must be. Part (c) needs no condition on the other signals, at the price of a cruder argument.

\begin{proof}
\textit{Idea.} By Equation~\eqref{eq:taudiff} below, the threshold rises by the slope of the cost minus a term proportional to the curvature of the value function. We bound the curvature by induction over value iteration: curvature carried over from the previous step shrinks, and new curvature arises only where the rule switches between asking and assuming. Part (c) uses a direct argument.

\textit{Setting.} The model, Lemma~\ref{lem:monotone}, and Theorem~\ref{thm:concave}(a) extend without change to the level space $[0,\infty)$. We use it because the proof compares an interval $[a,a']$ with the interval shifted by $r$, and near the top of $X$ the shifted interval would leave $X$, since $\up(\bar a)=\bar a$. The cost is unbounded on $[0,\infty)$, but the value is not: never asking costs $\sum_sP_sm_s/(1-\beta)$ from every level, and $\mathcal{T}$ still maps bounded functions to bounded functions, because each minimum is at most the cost of assuming. The results on $[0,\infty)$ give the results on $X$, because a process started in $X$ never leaves it, so the two problems have the same value on $X$.

\textit{Value iteration.} Let $V_0=0$ and $V_{i+1}=\mathcal{T}V_i$. Then $V_i$ is the optimal cost of the problem with $i$ periods. The $V_i$ increase with $i$, because every period adds a non-negative cost, and they converge uniformly to $W$: since $\mathcal{T}$ is a contraction with modulus $\beta$ on the bounded functions on $[0,\infty)$, $\|V_i-W\|_\infty\le\beta^i\|W\|_\infty$. Each $V_i$ is nondecreasing by Lemma~\ref{lem:monotone} and concave by the argument of Theorem~\ref{thm:concave}(a), applied to the problem with $i$ periods, in which the cost of every rule is again a straight line in the starting level. Define the threshold at step $i$ as $\tau_{i,s}(a)=c(a)+\beta q_s[V_i(ra+r)-V_i(ra)]$. Subtracting the term $\beta V_i(ra)$, which is common to both actions, from the Bellman step, as in the proof of Proposition~\ref{prop:threshold}, gives
\begin{equation}\label{eq:vi}
V_{i+1}(a)=\beta V_i(ra)+\sum_sP_s\min\{\tau_{i,s}(a),m_s\}.
\end{equation}

\textit{Curvature.} For $0\le a<a'$ define
\begin{equation*}
\mathcal{K}_i(a,a')=[V_i(a')-V_i(a)]-[V_i(a'+r)-V_i(a+r)],
\end{equation*}
the amount by which the increase of $V_i$ over $[a,a']$ shrinks when the interval is shifted to the right by $r$. It is non-negative because $V_i$ is concave. For $a<a'$, the cost part of $\tau_{i,s}$ rises by $\kappa\gamma(a'-a)$ and the price part changes by $-\beta q_s\mathcal{K}_i(ra,ra')$, so
\begin{equation}\label{eq:taudiff}
\tau_{i,s}(a')-\tau_{i,s}(a)=\kappa \gamma\,(a'-a)-\beta q_s\,\mathcal{K}_i(ra,ra').
\end{equation}
The threshold is therefore nondecreasing as long as the curvature is small. We show by induction that
\begin{equation*}
\mathcal{K}_i(a,a')\le M\,\kappa \gamma\,(a'-a)\quad\text{for all }0\le a<a',\qquad\text{with a constant $M$ such that }\beta r\bar qM\le1,
\end{equation*}
where $M$ is chosen separately in parts (a) and (b). Applied to the interval $[ra,ra']$, of length $r(a'-a)$, this bound and Equation~\eqref{eq:taudiff} give $\tau_{i,s}(a')-\tau_{i,s}(a)\ge\kappa\gamma(a'-a)(1-\beta rq_sM)\ge0$.

\textit{Induction.} For $i=0$, $V_0=0$ and $\mathcal{K}_0=0$. Assume the bound for $i$. By the remark after Equation~\eqref{eq:taudiff}, every $\tau_{i,s}$ is nondecreasing. Since $\mathcal{K}$ is a difference of differences, it is linear in $V$, and by Equation~\eqref{eq:vi} $\mathcal{K}_{i+1}(a,a')$ is the sum of two terms, one for each part of $V_{i+1}$.

The first term comes from $\beta V_i(ra)$. Shifting $a$ by $r$ shifts $ra$ by $r^2$, so this term is $\beta\{[V_i(ra')-V_i(ra)]-[V_i(ra'+r^2)-V_i(ra+r^2)]\}$, the shrinkage of an increase of $V_i$ under a shift by $r^2$. Since $V_i$ is concave, its increase over an interval of fixed length is nonincreasing in the position of the interval, and $r^2\le r$, so this shrinkage is at most the shrinkage under a shift by $r$: the first term is at most $\beta\mathcal{K}_i(ra,ra')$. This is the curvature carried over.

The second term comes from the capped thresholds $\min\{\tau_{i,s},m_s\}$, which equal the threshold while the rule asks and are flat at $m_s$ once it assumes. It is
\begin{equation*}
\sum_sP_s\big\{[\min(\tau_{i,s}(a'),m_s)-\min(\tau_{i,s}(a),m_s)]-[\min(\tau_{i,s}(a'+r),m_s)-\min(\tau_{i,s}(a+r),m_s)]\big\}.
\end{equation*} Because $\tau_{i,s}$ is nondecreasing, the second bracket is non-negative and can be dropped. The first bracket is zero if $\tau_{i,s}(a)\ge m_s$, since then both capped values equal $m_s$, and otherwise it is at most $\tau_{i,s}(a')-\tau_{i,s}(a)$. Only the signals under which the rule still asks at $a$ contribute. Let $w=\sum_{s:\tau_{i,s}(a)<m_s}P_s$ be the share of such signals and $w_q=\sum_{s:\tau_{i,s}(a)<m_s}P_sq_s$ the share of them that annoy. Using Equation~\eqref{eq:taudiff} for each of these signals, the second term is at most $w\kappa\gamma(a'-a)-\beta w_q\mathcal{K}_i(ra,ra')$. This is the new curvature, created where the rule switches between asking and assuming.

Adding the two terms and applying the induction hypothesis to the interval $[ra,ra']$, of length $r(a'-a)$,
\begin{equation*}
\mathcal{K}_{i+1}(a,a')\le w\,\kappa \gamma\,(a'-a)+\beta(1-w_q)\,\mathcal{K}_i(ra,ra')\le\kappa \gamma\,(a'-a)\,\big[w+\beta r(1-w_q)M\big].
\end{equation*}
The induction closes if the bracket is at most $M$.

(a) If $q=0$, then $\tau=c$ and the claim is immediate. Otherwise $w_q=wq$; take $M=1/q$. Then $w+\beta r(1-wq)/q\le1/q$ is equivalent to $wq+(1-wq)\beta r\le1$, which holds because the left side is a weighted average of 1 and $\beta r$, both at most 1. Also $\beta rqM=\beta r\le1$. The induction closes, and Equation~\eqref{eq:taudiff} gives $\tau_i(a')-\tau_i(a)\ge(1-\beta r)\kappa \gamma(a'-a)$.

(b) If $\bar q=0$ the claim is immediate. Otherwise take $M=1/(\beta r\bar q)$. The required inequality $w+(1-w_q)/\bar q\le1/(\beta r\bar q)$ is equivalent to $\beta r\,(1+w\bar q-w_q)\le1$, and $w\bar q-w_q=\sum_{s:\tau_{i,s}(a)<m_s}P_s(\bar q-q_s)\le\sum_sP_s(\bar q-q_s)=\bar q-q_{\mathrm{av}}$, so the condition of (b) suffices. Here the conclusion is only that each $\tau_s$ is nondecreasing, since $1-\beta rq_sM=1-q_s/\bar q$ may be zero.

\textit{Limit.} In both cases the bounds hold for every $i$. As $V_i\to W$ uniformly, the thresholds $\tau_{i,s}$ converge uniformly to $\tau_s$, and the bounds pass to the limit.

(c) Here we argue directly on $W$. Let $D(a)=W(a+r)-W(a)$, so that $\tau_s(a)=c(a)+\beta q_sD(ra)$. For $a<a'$, $D(ra)-D(ra')=[W(ra')-W(ra)]-[W(ra'+r)-W(ra+r)]\le W(ra')-W(ra)$, because the dropped bracket is non-negative by Lemma~\ref{lem:monotone}. By Theorem~\ref{thm:concave}(a), $W(ra')-W(ra)\le\kappa \gamma\,r\,(a'-a)/(1-\beta r)$. Hence $\tau_s(a')-\tau_s(a)\ge\kappa \gamma(a'-a)[1-\beta rq_s/(1-\beta r)]$, which is non-negative exactly when $\beta r(1+q_s)\le1$.
\end{proof}

Part (a) covers the case in which every question annoys. When only unneeded questions annoy, part (b) holds for all five detectors and three prevalences examined in Section~\ref{sec:numerics} when $r\le0.72$, and for 37 of the 75 combinations of detector, prevalence, and retention considered there. Part (c) covers retention up to $r=0.94$, for $\beta=0.99$, for a signal with $q_s=0.07$: this is the flag in the running example, on which $7\%$ of questions are unneeded.

\begin{Example}[Numerical evidence of failure of the cutoff form]\label{ex:counter}
Let $\beta=0.99$, $r=0.949$, three signals with $P=(0.092,0.788,0.120)$, $m=(0.289,0.223,0.220)$, $q=(0.894,0.510,0.895)$, and $c(a)=0.0828\,(1+0.71a)$. These values were found by a random search for violations (Appendix~\ref{sec:checks}). Numerically, under the first signal the optimal rule assumes for $a<0.36$, asks for $0.36\le a<2.25$, and assumes for $a\ge2.25$ (grid of 3841 points). The pattern is the same on every grid from 241 to 3841 points; the two switching levels move from $0.39$ and $2.33$ on the coarsest grid to the values given. The margins are not small relative to these changes: $\tau_1(0)-m_1$ lies between $2.9\times10^{-3}$ and $3.1\times10^{-3}$ on every grid, and $m_1-\tau_1(a)$ reaches $1.6\times10^{-2}$ inside the asking region. Signal 1 is rare, valuable, and likely to annoy, while signal 2 is frequent and valuable. At low annoyance the price $\lambda$ is high, because a rise in annoyance would make the frequent questions under signal 2 more expensive: a calm user is worth protecting for those questions. As $a$ grows, $\lambda$ falls faster than the cost rises (the concavity of Theorem~\ref{thm:concave}), and signal 1 becomes worth a question. At high annoyance the cost itself exceeds the loss of assuming, and the rule stops asking again. Here $\beta r(1+\bar q-q_{\mathrm{av}})=1.22$, so the condition of Theorem~\ref{thm:mono}(b) fails. The example rests on computation on a discretized annoyance level; we do not bound the discretization error, so it is a numerical counterexample rather than a proof.
\end{Example}

In Example~\ref{ex:counter} the signal with the largest loss also has a large probability of annoying. When only unneeded questions annoy, $q_s=1-m_s/G$ is decreasing in $m_s$, which excludes this configuration.

\begin{Conjecture}[Cutoff form]\label{conj:cutoff}
Let the cost be linear. If $m_s>m_{s'}$ implies $q_s\le q_{s'}$, then the optimal rule has cutoff form for every signal and every $r\in(0,1)$.
\end{Conjecture}

The condition says that a more valuable signal is never more likely to annoy, which excludes exactly the configuration of Example~\ref{ex:counter}. The main case of this paper satisfies it automatically, since $q_s=1-m_s/G$, so the conjecture would give cutoff form there for every retention, where Theorem~\ref{thm:mono}(b) covers only part of the grid. The conjecture concerns cutoff form, not monotone thresholds: when $q_s$ decreases in $m_s$, thresholds can decrease, but in the evidence only at levels where the signal is not asked. In a random search over 4529 instances with linear cost, two to four signals, and retention between 0.85 and 0.985, solved on a grid, no instance violated cutoff form, although 1026 had a non-monotone threshold (Appendix~\ref{sec:checks}). The evidence is numerical and limited to these ranges.

\subsection{Budgets as a Constant Price}

Some published assistants limit questions by a budget instead of pricing them~\cite{zhang2026askless}. The next result compares the two approaches.

\begin{Proposition}[Budgets]\label{prop:budget}
\begin{enumerate}[label=(\alph*)]
\item Consider the problem with constant cost $c$ and the additional constraint that the expected number of questions, discounted at rate $\beta$, does not exceed $B\ge0$. There exist $\mu\ge0$ and a rule of the form ``ask if $m_s>c+\mu$, assume if $m_s<c+\mu$, and randomize if $m_s=c+\mu$'' that is optimal for the constrained problem.
\item In the model of Section~\ref{sec:model}, the quantity added to the cost in the optimal rule is $q_s\lambda(a)$. It vanishes identically if $c$ is constant, and also if never asking is optimal.
\item Extend the model to $r=1$, so that $\up(a)=a+1$ and $\dn(a)=a$, and suppose $c(a)\ge\max_sm_s$ for all $a\ge a^\dagger$. Then from $a_0=0$ the optimal rule asks at most $\lceil a^\dagger\rceil$ annoyance-raising questions in total.
\end{enumerate}
\end{Proposition}

Part (a) says that a budget acts as a fixed fee $\mu$ on every question, the same for every signal and at every time; $\mu$ is the Lagrange multiplier, or shadow price, of the budget. Part (c) says that without recovery, annoyance is a one-way counter, and so it behaves like a budget on annoying questions.

\begin{proof}
(a) For a rule $\pi$ let $\mathcal{L}(\pi)$ be its expected discounted loss and $N_\beta(\pi)$ its expected discounted number of questions. With a constant cost there is no state: a decision affects neither later signals nor later costs. The total cost with the fee $\mu$, $\mathcal{L}(\pi)+\mu N_\beta(\pi)$, is therefore a sum of per-period costs that do not interact, and it is minimized by minimizing each term, that is, by asking exactly when $m_s>c+\mu$, with any randomization at ties. A rule that uses the history cannot do better, because the history carries no information about future costs. If the unconstrained static rule ($\mu=0$) satisfies the constraint, it is optimal. Otherwise, let $\mu$ increase from 0. Each time $c+\mu$ passes the loss $m_s$ of a signal, that signal drops out of the questions, starting from the signal with the smallest loss; randomizing at the tie fills the gap between two consecutive values. Hence $N_\beta(\pi_\mu)$ takes every value between $N_\beta(\pi_0)>B$ and $0$, and some $\pi_\mu$ has $N_\beta(\pi_\mu)=B$. For any feasible $\pi$,
\begin{equation*}
\mathcal{L}(\pi)\ge \mathcal{L}(\pi)+\mu(N_\beta(\pi)-B)\ge \mathcal{L}(\pi_\mu)+\mu(N_\beta(\pi_\mu)-B)=\mathcal{L}(\pi_\mu).
\end{equation*}
The first inequality holds because $\pi$ is feasible, so $N_\beta(\pi)\le B$, and $\mu\ge0$. The second holds because $\pi_\mu$ minimizes $\mathcal{L}+\mu N_\beta$ over all rules; the term $-\mu B$ is the same on both sides. The equality holds because $\pi_\mu$ exhausts the budget. Hence no feasible rule has a smaller loss than $\pi_\mu$, which is itself feasible. This is the Lagrangian sufficiency argument~\cite{everett1963lagrange}; for general constrained MDPs, see~\cite{beutler1985constraint,sennott1991constrained,altman1999constrained}.

(b) The first two statements are Proposition~\ref{prop:threshold} and Corollary~\ref{cor:basic}(b). If never asking is optimal, $W$ is constant and so $\lambda\equiv0$.

(c) Lemma~\ref{lem:monotone} and Proposition~\ref{prop:threshold} hold for $r=1$ on $X=[0,\infty)$: $W$ is bounded by the value of never asking, $\mathcal{T}$ maps bounded functions to bounded functions, and the proofs are unchanged. By Corollary~\ref{cor:basic}(d), no question is asked at levels $a\ge a^\dagger$. Starting from $a_0=0$, the level after $k$ annoyance-raising questions is exactly $k$, because each such question adds one and nothing is subtracted. A question is asked only while $a<a^\dagger$, so annoyance-raising questions can be asked only at the integer levels $0,1,\dots,\lceil a^\dagger\rceil-1$, of which there are $\lceil a^\dagger\rceil$. Questions that do not raise annoyance leave the level unchanged and are not limited by this bound.
\end{proof}

Outside these two cases the correction need not be constant: in the scenario of Figure~\ref{fig:threshold} it varies with the level. This is the difference from a budget, which by part (a) acts as the same fee on every question.

With a constant cost, a budget on the expected discounted number of questions is therefore equivalent to a constant price on every question. Other kinds of budget are different constraints. A hard cap on the total number of questions makes the remaining allowance part of the state, and a limit per window of tasks makes the recent history part of it; neither is equivalent to a constant price in general. The correction in our model differs from this in two ways. Its size $\lambda(a)$ can vary with the level, and its weight $q_s$ makes it fall on questions in proportion to their chance of being unneeded, whereas a budget counts all questions alike. Part (c) should not be read as saying that the optimal rule without recovery is a budget: it bounds the number of annoyance-raising questions, and below $a^\dagger$ the thresholds still vary with the level. With recovery ($r<1$), annoyance decays in every period without an annoyance-raising question. It need not fall: under a rule that keeps asking it can rise toward $r/(1-r)$. But no finite number of questions uses up an allowance, and the optimal rule may go on asking indefinitely. Annoyance then limits the rate of unneeded questions and not their total number.

\begin{Remark}[Whittle index]\label{rem:whittle}
In a restless bandit problem~\cite{whittle1988restless}, a decision maker repeatedly chooses which of several projects to activate, and every project changes state whether it is active or not. Whittle replaced the constraint on activations by a constant subsidy, the same in every period, paid whenever a project is left passive; the Whittle index of a state is the subsidy at which activating the project and leaving it passive are equally good. Like the budget price $\mu$ of Proposition~\ref{prop:budget}(a), this subsidy is a constant price. Our threshold $\tau_s(a)$ is also an indifference level: the loss of assuming at which asking and assuming are equally good at level $a$. The two are nonetheless different objects. In Whittle's construction the alternative to acting is a fixed payment that recurs in every future period; here the alternative to asking is the loss of assuming, which is drawn anew in every period from the signal distribution, and $\tau_s(a)$ is computed with that random future rather than with a fixed payment.
\end{Remark}

\subsection{Cost of a Miscalibrated Detector}

The assistant decides with what it believes about its detector and about the prevalence of ambiguity. A believed value is marked with a hat: $\hat m_s$ is the believed loss, and $\hat q_s$, $\hat P_s$, and $\hat p$ are defined in the same way. We first consider a constant cost $c$, the static case.

\begin{Proposition}[Miscalibration]\label{prop:miscal}
Let the cost be constant, $c(a)\equiv c$. Suppose the assistant decides with believed losses $\hat m_s$ while the true losses are $m_s$. Its expected excess cost per task is
\begin{equation}\label{eq:miscal}
\sum_{s\in S}P_s\,|m_s-c|\;\ind\{(\hat m_s>c)\ne(m_s>c)\}.
\end{equation}
\end{Proposition}

\begin{proof}
The assistant asks under signal $s$ if and only if $\hat m_s>c$, and the correct decision is to ask if and only if $m_s>c$. If the two agree, there is no excess. If the assistant asks when it should not, it pays $c$ instead of $m_s\le c$; if it assumes when it should ask, it pays $m_s$ instead of $c<m_s$. Either way the excess is $|m_s-c|$. Averaging over the signals with their true frequencies $P_s$ gives Equation~\eqref{eq:miscal}. With a constant cost every period has the same expected excess, so the excess per task equals the normalized discounted excess.
\end{proof}

A wrong belief that leaves every decision unchanged costs nothing, however large it is; we call the range of such beliefs the \emph{dead zone}. When a belief crosses the cost, the excess cost \emph{jumps}, by $P_s|m_s-c|$. The size of the jump depends on how far the true loss is from the cost, not on how large the error in the belief is: a small error can be costly, and a large one free.

With annoyance, Proposition~\ref{prop:pdl} gives the corresponding expression with $\tau_{s_t}(a_t)$ in place of $c$. The comparison is then made along the path of the rule that the assistant follows, so the excess is no longer a closed formula and has to be computed. In the static case, beliefs about the detector's error rates and about the prevalence $p$ enter only through $\hat m_s$. In the dynamic model they enter in three ways: through $\hat m_s$, through $\hat q_s$, and through the signal frequencies $\hat P_s$ that the beliefs imply. The last of these shape the believed continuation value and hence the price of future annoyance, so two beliefs with the same $\hat m_s$ and $\hat q_s$ can lead to different decisions. For example, let $G=0.2$, $c(a)=0.006(1+0.5a)$, $r=0.9$, and $\beta=0.99$, and consider two beliefs that agree on what each signal means, $p_s=(0.9,0.1)$ for a flag and no flag, and hence on $\hat m_s$ and $\hat q_s$, but differ in how often a flag occurs; they imply prevalences 0.26 and 0.74. If a flag occurs with probability $0.2$, the optimal rule asks on an unflagged task at rest; if it occurs with probability $0.8$, it does not. The reason is the one of Example~\ref{ex:counter}: when valuable flagged questions are frequent, a calm user is worth protecting, and questions without a flag, which are usually unneeded, are not asked. When we evaluate a wrong belief in the dynamic model (Section~\ref{sec:numerics}), the assistant uses the rule that is optimal for its believed $p$ and error rates, including the $\hat P_s$ they imply, while signals arrive with their true frequencies.

\section{Learning the User's Tolerance}\label{sec:learning}

So far the assistant knew the user's cost multiplier $\theta$. A new user's tolerance is not known in advance; the assistant has to learn it from how the user reacts to questions. The natural approach is to keep a belief about the user, update it after every reaction, and act on the current belief. This section asks whether such an assistant ends up behaving as if it knew the user, and how it can fail. It can fail by lock-out: it stops asking and therefore stops learning (Theorem~\ref{thm:lockout}). Under a condition on the possible users it succeeds, and its mistakes add up to a bounded total (Theorem~\ref{thm:regret}). Two remedies remove lock-out (Section~\ref{sec:remedies}), and Section~\ref{sec:ident} asks what reactions to questions can reveal about the annoyance dynamics themselves.

The parameter $\theta$ is the cost multiplier of Section~\ref{sec:model}; only $\theta$ is unknown, and everything else listed under ``Information'' in Section~\ref{sec:model} remains known. We assume that $\theta$ takes one of finitely many values $\theta_h$, indexed by $h\in H$. We call each $h$ a \emph{type} of user, or a hypothesis about the user; finitely many types are a simplification, as in a division of users into segments. The true type is $h^*$. We write $c_h$, $W_h$, $Q_h$, and $\tau_{h,s}$ for the cost, value, action value ($Q$ as defined before Proposition~\ref{prop:pdl}), and thresholds of Sections~\ref{sec:model} and~\ref{sec:structure}, computed with $\theta=\theta_h$.

After each question asked at level $a$, the assistant observes a binary reaction $y$ of the user, where $y=1$ is a negative reaction: visible irritation, a curt answer, explicit negative feedback, or a complaint. A user of type $h$ reacts negatively with probability $\Prob_h(y=1\mid a)=\rho_h(a)$, and the functions $\rho_h$ are known. The assistant holds a belief $b=(b_h)_{h\in H}$, the probability it assigns to each type; its initial belief, before any reaction, is called the \emph{prior}, and a \emph{uniform} prior gives every type the same weight. After a reaction $y$ to a question asked at level $a$, the belief is updated by Bayes' rule,
\begin{equation*}
b_h\;\leftarrow\;\frac{b_h\,\rho_h(a)^y\,(1-\rho_h(a))^{1-y}}{\sum_{h'\in H}b_{h'}\,\rho_{h'}(a)^y\,(1-\rho_{h'}(a))^{1-y}},
\end{equation*}
and it changes only after questions, since only questions produce reactions. The assistant uses the \emph{belief-averaged rule}
\begin{equation*}
\text{ask if and only if}\quad m_s>\bar\tau_s(a;b):=\sum_{h\in H}b_h\,\tau_{h,s}(a).
\end{equation*}
The rule averages the types' thresholds under the current belief. By Proposition~\ref{prop:threshold}, the difference between the costs of the two actions is linear in the threshold, so this is the action that minimizes the belief-weighted expected cost, $\sum_{h\in H} b_h Q_h(a,s,x)$. For example, an assistant that is 80\% sure that the user is tolerant and 20\% sure that the user is sensitive uses a threshold close to that of a tolerant user, but somewhat more cautious. The rule does not plug in a point estimate of $\theta$. We call an assistant that uses it the \emph{belief-averaged learner} (BA). The rule is the QMDP approximation~\cite{littman1995qmdp}, applied to an unknown user type instead of a hidden state: it selects actions using belief-weighted known-type action values, without accounting for how future observations may change the belief.

A learner that learns only from reactions to its own questions can stop learning if it stops asking. We say that the learner is \emph{locked out} if it never asks a question. Lock-out is harmful only when the true user should be asked; if the user really is so sensitive that even an assistant that knew the type would never ask, never asking is correct. The next result says exactly when lock-out happens and what it costs.

\begin{Theorem}[Lock-out]\label{thm:lockout}
Let $a_0=0$ and let $b$ be the prior. With probability one, the belief-averaged learner never asks a question if and only if
\begin{equation}\label{eq:lockout}
\sum_{h\in H}b_h\,\tau_{h,s}(0)\ge m_s\quad\text{for every }s\in S.
\end{equation}
In that case its belief never changes. For every $t$, the expected per-period gap of Proposition~\ref{prop:pdl} at time $t$ equals
$\sum_{s\in S} P_s\,\bigl(m_s-\tau_{h^*,s}(0)\bigr)^{+}$, so its expected discounted cost exceeds
that of an assistant that knows $h^*$ by
\[
  \frac{1}{1-\beta}\sum_{s\in S} P_s\,\bigl(m_s-\tau_{h^*,s}(0)\bigr)^{+}.
\]\end{Theorem}

In words: if at the very start no signal seems worth a question under the belief, the learner never asks. Nothing then changes. The level stays at rest, since a level of zero that decays remains zero, and the belief stays as it is, since it changes only after reactions. So the same decision is made in every period. The loss in each period comes only from the signals on which an assistant that knew the true type would ask, and each of them costs the distance between its loss and the true threshold. If the true type would not ask either, the loss is zero.

\begin{proof}
If condition~\eqref{eq:lockout} holds, no question is asked at $t=0$, so $a_1=\dn(0)=0$ and, without a reaction, $b$ is unchanged; by induction the same holds at every $t$. Conversely, if condition~\eqref{eq:lockout} fails for some $s$, then the level and the belief stay unchanged until the first question, and a question is asked the first time $s$ occurs, which happens with probability one since $P_s>0$. The excess cost follows from Proposition~\ref{prop:pdl} with $a_t\equiv0$: the learner always assumes, and the optimal rule of type $h^*$ asks at rest exactly under the signals with $m_s>\tau_{h^*,s}(0)$, at a cost of $m_s-\tau_{h^*,s}(0)$ each. This gap is the same in every period, and summing it with weights $\beta^t$ gives the factor $1/(1-\beta)$.
\end{proof}

\begin{Corollary}[A sufficient prior for lock-out]\label{cor:lockout}
Let $h$ be a type that is never asked at rest, that is, $\tau_{h,s}(0)\ge m_s$ for all $s$. Then prior mass $b_h\ge\max_sm_s/\tau_{h,s}(0)$ on $h$ alone suffices for lock-out, however the remaining mass is spread over the other types.
\end{Corollary}

\begin{proof}
Every threshold is positive, since $\tau_{h',s}\ge c>0$. Dropping all types except $h$ from the average therefore makes it smaller: $\sum_{h'}b_{h'}\tau_{h',s}(0)\ge b_h\tau_{h,s}(0)$. By the assumption on $b_h$, $b_h\tau_{h,s}(0)\ge m_s$ for every $s$, which is condition~\eqref{eq:lockout}. The assumption that $h$ is never asked at rest is what makes the required mass at most 1.
\end{proof}

Lock-out occurs when the assistant is too confident that the user is very sensitive, and wrong. It is self-confirming. The assistant never asks, so it never sees a reaction that could correct it. This is an instance of what the literature on Bayesian control calls \emph{incomplete learning}: a decision maker who acts on its current belief can stop producing the information that would change it~\cite{easley1988controlling,aghion1991optimal}.

\begin{Assumption}[Conditions for learning]\label{ass:learn}
\begin{enumerate}[label=(\roman*)]
\item $H$ is finite, $h^*\in H$, and the prior is positive on $H$.
\item There is $\varepsilon>0$ with $\rho_h(a)\in[\varepsilon,1-\varepsilon]$; each $\rho_h$ is continuous; and $\rho_h(a)\ne\rho_{h^*}(a)$ for all $a\in X$ and $h\ne h^*$.
\item $\varphi$ is continuous.
\item There is a signal, denoted $s^\circ$, with $\max_{h\in H}\tau_{h,s^\circ}(0)<m_{s^\circ}$.
\end{enumerate}
\end{Assumption}

Each part is used in the proof of Theorem~\ref{thm:regret}. Part (i) says that the true type is among the types considered and that none is excluded in advance; otherwise no amount of evidence could single it out. Part (ii) says that no single reaction is certain, so that each reaction moves the belief by a bounded amount, and that every wrong type reacts differently from the true type at every annoyance level, so that every question teaches something about every wrong type. Part (iii) makes the thresholds continuous in the level. Part (iv) asks that under some signal even the most cautious type, the one with the largest threshold, asks at rest. Since an average of thresholds is at most their maximum, under $s^\circ$ at rest the learner asks whatever its belief, so lock-out is excluded for every prior; this is stronger than the failure of condition~\eqref{eq:lockout} for one given prior. In Section~\ref{sub_sec:learning}, the experiments with five types satisfy the assumption, and the experiment with a sixth, very sensitive type violates part (iv) by design.

To measure how far the learner's thresholds can be from the true ones, let
\begin{equation*}
\Gamma=\max_{h,s}\,\sup_{a\in X}\,|\tau_{h,s}(a)-\tau_{h^*,s}(a)|,
\end{equation*}
the largest distance between a wrong type's threshold and the true one. It is finite because all thresholds are bounded on $X$.

The next result measures the learner's mistakes. In each period, let $\Delta_t$ be the gap of Proposition~\ref{prop:pdl} for the learner, relative to the optimal rule of the true type, without the discount factor:
\begin{equation*}
\Delta_t=\big|m_{s_t}-\tau_{h^*,s_t}(a_t)\big|\;\ind\{\text{the learner's action at time $t$ is not optimal for type $h^*$ at }(a_t,s_t)\}.
\end{equation*}
We call $\E\sum_{t=0}^{T}\Delta_t$ the cumulative \emph{action-gap regret}, and write regret for short. It adds up the learner's mistakes, each measured in the level where the learner actually is. It is not the usual regret, which compares the costs that two rules incur along their own paths.

\begin{Theorem}[Bounded action-gap regret]\label{thm:regret}
Under Assumption~\ref{ass:learn}, there is a constant $C<\infty$ such that $\E\sum_{t=0}^{T}\Delta_t\le C$ for all $T$.
\end{Theorem}

In words, the learner's mistakes have a bounded total cost in expectation, and the expected cost of a mistake in period $t$ decays geometrically in $t$.

\begin{proof}
\textit{Idea.} A mistake costs at most $\Gamma$ times the belief in wrong types (Step 1). Questions keep being asked (Steps 2 and 3). As questions accumulate, the belief in wrong types shrinks exponentially in their number, except on events of exponentially small probability (Step 4). Hence the expected mistake decays geometrically, and the sum is finite (Step 5).

\textit{Step 1 (size of a mistake).} The learner and the optimal rule of type $h^*$ decide differently at $(a,s)$ only if $m_s$ lies between the averaged threshold $\bar\tau_s(a;b)$ and the true threshold $\tau_{h^*,s}(a)$; otherwise both thresholds lead to the same decision. Then the distance from $m_s$ to the true threshold is at most the distance between the two thresholds. That distance is a weighted sum of differences in which only wrong types contribute, since the true type contributes zero: $\bar\tau_s(a;b)-\tau_{h^*,s}(a)=\sum_{h\ne h^*}b_h[\tau_{h,s}(a)-\tau_{h^*,s}(a)]$. Hence $|m_s-\tau_{h^*,s}(a)|\le(1-b_{h^*})\,\Gamma$, and
\begin{equation*}
\Delta_t\le\Gamma\,(1-b_{h^*}(t)),
\end{equation*}
where $b_{h^*}(t)$ is the belief in the true type at time $t$ and $1-b_{h^*}(t)$ is the total belief in wrong types.

\textit{Step 2 (asking near rest).} By Lemma~\ref{lem:monotone} and Assumption~\ref{ass:learn}(iii), each $W_h$ is continuous, so each $\tau_{h,s^\circ}$ is continuous. By Assumption~\ref{ass:learn}(iv) there is therefore $a_1>0$ with $\max_h\tau_{h,s^\circ}(a)<m_{s^\circ}$ for $a\in[0,a_1]$. Since $\bar\tau$ is an average of the $\tau_h$, the learner asks whenever $a\le a_1$ and the signal is $s^\circ$, whatever its belief.

\textit{Step 3 (questions recur).} Without a question the level is multiplied by $r$ in each period, so from any level, even $\bar a$, it falls below $a_1$ after a fixed number of quiet periods: let $t_0$ be the least integer with $r^{t_0}\bar a\le a_1$, and let $L=t_0+1$. Fix a window of $L$ consecutive periods. If a question is asked in one of its first $t_0$ periods, the window contains a question. If not, annoyance has decayed by the factor $r$ in each of these $t_0$ quiet periods, so in the last period $a\le r^{t_0}\bar a\le a_1$, wherever it started. The signal of that period is drawn independently of everything before, so it is $s^\circ$ with probability $P_{s^\circ}$; and under $s^\circ$ at $a\le a_1$ the learner asks whatever its belief (Step 2). Hence, whatever happened before the window, it contains a question with probability at least $P_{s^\circ}$.

Let $K_t$ be the number of questions asked before time $t$. It is not a sum of independent trials, because each decision depends on the past. But since every window contains a question with probability at least $P_{s^\circ}$ whatever happened before, the number of windows with a question is at least as large, in distribution, as the number of successes in $\lfloor t/L\rfloor$ independent trials that each succeed with probability $P_{s^\circ}$; we say that $K_t$ stochastically dominates this binomial count. For such trials the Chernoff bound states that the probability of fewer than half the expected number of successes is at most $\exp(-\text{expected number}/8)$; it falls exponentially as the number of trials grows. Hence
\begin{equation*}
\Prob\big(K_t<P_{s^\circ}\lfloor t/L\rfloor/2\big)\le\exp\big(-P_{s^\circ}\lfloor t/L\rfloor/8\big).
\end{equation*}

\textit{Step 4 (the belief concentrates).} 
We first check that the quantities below are defined for every $k$. By Step~3 the
probabilities $P(K_t < P_{s^\circ}\lfloor t/L\rfloor/2)$ decay exponentially, so their sum
over $t$ is finite. By the Borel--Cantelli lemma, which says that if the probabilities of a
sequence of events have a finite sum then with probability one only finitely many of the
events occur, $K_t$ eventually exceeds $P_{s^\circ}\lfloor t/L\rfloor/2$, and infinitely many questions are asked with probability one. We index reactions by question number: the $k$th reaction is observed at the time of the $k$th question, which is finite with
probability one, and ``given the past'' below means given the history up to the decision
to ask that question.

For two reaction probabilities $\rho,\rho'\in(0,1)$, the Kullback--Leibler divergence $\KL(\rho\,\|\,\rho')=\rho\log(\rho/\rho')+(1-\rho)\log((1-\rho)/(1-\rho'))$ measures how easily one reaction tells the two apart; it is zero only if $\rho=\rho'$. Let
\begin{equation*}
\delta=\min_{h\ne h^*}\,\min_{a\in X}\,\KL\big(\rho_{h^*}(a)\,\|\,\rho_h(a)\big),
\end{equation*}
the least information that one question gives against any wrong type. By Assumption~\ref{ass:learn}(ii), the minimand is positive and continuous on the compact set $X$, so $\delta>0$. Fix $h\ne h^*$, and let $\Lambda_k$ be the log-likelihood ratio of $h^*$ against $h$ after $k$ questions: the sum over these questions of $\log[\Prob_{h^*}(y)/\Prob_h(y)]$. By Bayes' rule the posterior odds of $h$ against $h^*$ equal the prior odds times $e^{-\Lambda_k}$. Under $h^*$, each increment of $\Lambda_k$ has conditional mean at least $\delta$, whatever the levels at which the questions were asked, since its mean is a divergence; and its absolute value is at most $\ell=\log((1-\varepsilon)/\varepsilon)$, because no reaction probability lies outside $[\varepsilon,1-\varepsilon]$. The increments are not independent, because the learner chooses when to ask based on what it has seen. The Azuma--Hoeffding inequality~\cite{azuma1967weighted} plays the role of the Chernoff bound for such dependent steps: if a process rises on average by a fixed amount per step and every step is bounded, the probability that it rises by less than half the expected amount falls exponentially. Applied to $\Lambda_k$ minus the sum of its conditional means, whose steps are bounded by $2\ell$, it gives $\Prob(\Lambda_k\le k\delta/2)\le\exp(-k\delta^2/(32\ell^2))$; the constant 32 comes from the bound $2\ell$ on these centered steps. On the complementary event the posterior odds of $h$ against $h^*$ are at most $O\,e^{-k\delta/2}$, where $O=\max_{h\ne h^*}b_h(0)/b_{h^*}(0)$ is the largest prior odds against the true type.

Let $b^{(k)}$ be the belief in the true type after the first $k$ questions. Summing the two cases over the $|H|-1$ wrong types, and bounding the belief in a wrong type by 1 on the unlikely event,
\begin{equation*}
\E\big[1-b^{(k)}\big]\le(|H|-1)(1+O)\,e^{-\chi k},\qquad \chi=\min\{\delta/2,\ \delta^2/(32\ell^2)\}.
\end{equation*}

\textit{Step 5 (sum).} The belief at time $t$ is the belief after the $K_t$ questions asked before $t$: $b_{h^*}(t)=b^{(K_t)}$. Let $j_t=P_{s^\circ}\lfloor t/L\rfloor/2$. On the event $\{K_t\ge j_t\}$, $1-b^{(K_t)}$ is one of the terms of the sum $\sum_{k\ge j_t}(1-b^{(k)})$, all of which are non-negative, so it is at most that sum; this bound is crude but enough. On the complementary event, $1-b_{h^*}(t)\le1$. By Step 1,
\begin{equation*}
\E\Delta_t\le\Gamma\,\Big[\Prob(K_t<j_t)+\sum_{k\ge j_t}(|H|-1)(1+O)\,e^{-\chi k}\Big].
\end{equation*}
By Step 3 the first term decays geometrically in $t$, and by Step 4 so does the second, since $j_t$ grows linearly in $t$. The expected mistake therefore decays geometrically in $t$, and the sum over $t$ of a geometrically decaying sequence is finite.
\end{proof}

This regret is not the usual finite-horizon regret, which compares the costs that two rules incur over the same horizon. The learner and the optimal rule visit different annoyance levels, and the gaps $\Delta_t$ are measured with the value function of the discounted problem. Proposition~\ref{prop:pdl} supplies the link to costs, since it holds for history-dependent rules. The expected discounted cost of the learner exceeds the optimal cost $W_{h^*}(a_0)$ by $\E\sum_t\beta^t\Delta_t\le C$. The same holds from any period $t$ onwards: the expected excess of the learner's discounted cost-to-go over the optimal one is at most $\E\sum_{k\ge t}\Delta_k$, which tends to zero geometrically by Step~5. We do not claim a bound on the undiscounted difference between the cumulative costs of the two rules.

\subsection{Two Ways out of Lock-Out}\label{sec:remedies}

Theorem~\ref{thm:lockout} shows that the belief-averaged learner can be locked out. Lock-out has two causes. The learner acts deterministically on its belief, so a belief that rules out asking rules it out in every period; and it learns only from reactions to its own questions, so without questions the belief never moves. Each of the two remedies below removes one cause: posterior sampling makes the decision random, and passive observations let the assistant learn without asking. For example, with a 90\% belief that the user is of a very sensitive type, the belief-averaged learner may never ask, although a single calm reaction would raise its belief in a tolerant type from 10\% to over 99\%.

The \emph{posterior-sampling} learner draws a type $h_t$ from its current belief in each period and asks if and only if $m_{s_t}>\tau_{h_t,s_t}(a_t)$. It acts as the sampled type would. An assistant that is 80\% sure that the user is tolerant and 20\% sure that the user is sensitive acts as a tolerant user's assistant in 80\% of the periods and as a sensitive user's assistant in the rest. This is Thompson sampling~\cite{thompson1933likelihood}, which in reinforcement learning is known as posterior sampling~\cite{strens2000bayesian,osband2013more}. There, one sample is usually kept for a whole episode; here a new type is drawn in every period.

\begin{Proposition}[Posterior sampling]\label{prop:ps}
Let Assumption~\ref{ass:learn}(i)--(iii) hold, and suppose that the true type asks at rest: $\tau_{h^*,s^\circ}(0)<m_{s^\circ}$ for some signal $s^\circ$. Then, for every prior that is positive on $H$, the posterior-sampling learner asks infinitely many questions with probability one, its belief in $h^*$ converges to one with probability one, and $\E\Delta_t\to0$.
\end{Proposition}

The condition is weaker than Assumption~\ref{ass:learn}(iv): only the true type, not every type, must ask at rest. This is why the result holds for every prior. Whatever the belief, the true type is sampled with positive probability, and when it is sampled at rest under $s^\circ$, a question is asked. The result says that the mistakes in a period become rare, but it gives no rate and no bound on their sum, unlike Theorem~\ref{thm:regret}.

\begin{proof}
\textit{Idea.} The belief in the true type never falls to zero, so the true type keeps being sampled, questions keep being asked, and together their reactions concentrate the belief on the true type.

\textit{The belief in the truth stays positive.} A martingale is a sequence of random variables whose expected next value, given everything seen so far, equals the current value, as the fortune of a player in a fair game. For each $h\ne h^*$, the posterior odds $b_t(h)/b_t(h^*)$ change only after questions, and under $h^*$ they form a non-negative martingale: the expected factor by which a reaction multiplies them is $\sum_y\Prob_{h^*}(y)\,\Prob_h(y)/\Prob_{h^*}(y)=1$. Hence $(1-b_t(h^*))/b_t(h^*)$, their sum over $h\ne h^*$, is a non-negative martingale too. A non-negative martingale converges with probability one to a finite limit, so the odds against the truth stay bounded along every path, and $\underline b=\inf_tb_t(h^*)>0$ with probability one.

\textit{Questions recur.} By continuity there is $a_1>0$ with $\tau_{h^*,s^\circ}(a)<m_{s^\circ}$ on $[0,a_1]$. Define $t_0$ and $L$ as in Step 3 of the proof of Theorem~\ref{thm:regret}. In any window of $L$ periods, either a question is asked in the first $t_0$ periods, or the belief is unchanged and $a\le a_1$ in the last period; a question is then asked if the signal is $s^\circ$ and the sampled type is $h^*$. Conditionally on the history before the window, a question is therefore asked in the window with probability at least $P_{s^\circ}\,b(h^*)\ge P_{s^\circ}\,\underline b$, where $b$ is the belief at the start of the window. These conditional probabilities sum to infinity. The conditional form of the Borel--Cantelli lemma, due to L\'evy, states that for events that may depend on the past, if the conditional probabilities given the past sum to infinity, then infinitely many of the events occur with probability one. So questions occur in infinitely many windows.

\textit{The belief concentrates.} With the notation of Step 4 of the proof of Theorem~\ref{thm:regret}, $\Lambda_k$ minus the sum of its conditional means is a martingale with bounded increments. By the strong law of large numbers for such martingales, it divided by $k$ tends to zero, so $\liminf_k\Lambda_k/k\ge\delta>0$ with probability one. Hence $\Lambda_k\to\infty$, and the belief in each $h\ne h^*$ tends to zero.

\textit{Mistakes vanish.} The learner can differ from the optimal rule only when $h_t\ne h^*$, which happens with probability $1-b_t(h^*)$ given the past. When it does, $m_{s_t}$ lies between the sampled threshold and the true one, so, as in Step 1 of the proof of Theorem~\ref{thm:regret}, $\Delta_t\le\Gamma$. Hence $\E\Delta_t\le\Gamma\,\E[1-b_t(h^*)]$. Since $1-b_t(h^*)\to0$ with probability one and is bounded by 1, its expectation tends to zero by the bounded convergence theorem.
\end{proof}

Posterior sampling escapes every prior under which the belief-averaged learner is locked out, provided the true type is one that should be asked. The price is that it occasionally asks users who should not be asked; Section~\ref{sub_sec:learning} measures both effects.

The second cause of lock-out is that the assistant learns only from reactions to its own questions. Interruption-management systems instead infer a user's characteristics from observed work behavior, without asking~\cite{shrot2014crisp}. An assistant can likewise observe, without asking, how often the user edits or overrides its output, how quickly and how curtly the user answers, or which explicit settings the user has chosen. We model such information as a \emph{passive observation} $z_t$ that the assistant receives in every period, whether or not a question is asked, and uses to update its belief. We assume that $z_t$ takes values in a finite set, that a user of type $h$ produces the value $z$ with probability $\Prob_h(z_t=z)=\nu_h(z)>0$, so that every value is possible for every type, and that the observations are independent across periods and of the reactions, given the type. These are modeling assumptions (Section~\ref{sec:discussion}).

\begin{Proposition}[Passive observations]\label{prop:passive}
Let Assumption~\ref{ass:learn}(i) hold, let $\rho_h(a)\in[\varepsilon,1-\varepsilon]$, and let $\nu_h\ne\nu_{h^*}$ for all $h\ne h^*$. Put $\delta_z=\min_{h\ne h^*}\KL(\nu_{h^*}\,\|\,\nu_h)$ and $\ell_z=\log((1-\varepsilon)/\varepsilon)+\max_{h,z}|\log(\nu_{h^*}(z)/\nu_h(z))|$. Then, for the belief-averaged learner and every prior that is positive on $H$,
\begin{equation}\label{eq:passive}
\E\sum_{t\ge0}\Delta_t\;\le\;\Gamma\,(|H|-1)\left[\frac{O}{1-e^{-\delta_z/2}}+\frac{1}{1-e^{-\delta_z^2/(32\ell_z^2)}}\right],
\end{equation}
where $O$ is the largest prior odds against $h^*$, as in Step 4 of the proof of Theorem~\ref{thm:regret}. No type is required to ask at rest, and reactions need not be informative.
\end{Proposition}

Here $\delta_z$ is the least information that one passive observation gives against any wrong type; it is positive because every wrong type produces the observations with different probabilities. The constant $\ell_z$ bounds how much one period, with a passive observation and possibly a reaction, can move the log-likelihood ratio; $\varepsilon$ is still needed for this bound, although reactions need not distinguish the types. The intuition is that information now arrives in every period, whatever the learner does, so learning never stops: lock-out becomes a delay.

\begin{proof}
Fix $h\ne h^*$. Let $\tilde\Lambda_t$ be the log-likelihood ratio of $h^*$ against $h$ after $t$ periods; unlike $\Lambda_k$ in the proof of Theorem~\ref{thm:regret}, it is indexed by periods, not by questions. It is the sum of one passive increment per period and one reaction increment per question. Under $h^*$ each passive increment has conditional mean $\KL(\nu_{h^*}\|\nu_h)\ge\delta_z$, and each reaction increment has conditional mean $\KL(\rho_{h^*}(a)\|\rho_h(a))\ge0$; so the total increment of a period has conditional mean at least $\delta_z$, whether or not a question is asked, and absolute value at most $\ell_z$. As in Step 4 of the proof of Theorem~\ref{thm:regret}, the Azuma--Hoeffding inequality gives $\Prob(\tilde\Lambda_t\le t\delta_z/2)\le\exp(-t\delta_z^2/(32\ell_z^2))$, and on the complementary event the posterior odds of $h$ against $h^*$ are at most $Oe^{-t\delta_z/2}$. Bounding the belief in $h$ by 1 on the first event and by its odds on the second, and summing over the $|H|-1$ wrong types,
\begin{equation*}
\E[1-b_t(h^*)]\le(|H|-1)\big[O\,e^{-t\delta_z/2}+e^{-t\delta_z^2/(32\ell_z^2)}\big].
\end{equation*}
Step 1 of the proof of Theorem~\ref{thm:regret} gives $\Delta_t\le\Gamma\,(1-b_t(h^*))$. Summing over $t\ge0$, each of the two terms is a geometric series, $\sum_te^{-tx}=1/(1-e^{-x})$, which gives the bound~\eqref{eq:passive}.
\end{proof}

With passive observations, lock-out is no longer absorbing: it becomes a delay. The bound~\eqref{eq:passive} grows only linearly in the prior odds. Unlike Theorem~\ref{thm:regret}, the result needs neither informative reactions nor a type that asks at rest. A rough estimate of the delay follows from the proof. The averaged threshold falls below the loss of some signal only when the belief in the wrong, sensitive types has become small, that is, when their odds have fallen by a factor of about the prior odds. The log odds fall by about the divergence per period, so a locked-out learner starts to ask after roughly $\log(\text{prior odds})$ divided by the divergence of the passive observation between the true type and the dominant wrong type. This is a heuristic, not a bound; the simulations in Section~\ref{sub_sec:learning} agree with it in order of magnitude.

\subsection{What Reactions Can Identify}\label{sec:ident}

The growth rate $\gamma$ and the retention $r$ have not been measured for any assistant (Section~\ref{sec:intro}). The rest of the paper takes them as known. This subsection steps outside that assumption and asks what a study that measures them must do. It is about designing a measurement, not about the learner. We take the cost without the fixed part, $c=c_0\theta(1+\gamma a)$, that is, $\sigma=0$; a known $\sigma$ can be subtracted. The reaction model is the one of this section with a common link: a user whose question costs $c$ reacts negatively with probability $\rho(c)$, so that $\rho_h(a)=\rho(c_h(a))$; Section~\ref{sub_sec:learning} uses a logistic $\rho$.

\begin{Proposition}[Identification]\label{prop:ident}
Let reactions follow $\Prob(y=1)=\rho(c)$ with $\rho$ known, differentiable with $\rho'>0$, and taking values in $(0,1)$, where $c=c_0\theta(1+\gamma a)$ is the cost of the question that was asked, $c_0$ is known, $\theta>0$, and $\gamma>0$. In parts (a) and (b), $r$ is known, so the level $a$ of every question can be computed, and $\theta$ and $\gamma$ are unknown. In part (c), $\theta$, $\gamma$, and $r$ are all unknown.
\begin{enumerate}[label=(\alph*)]
\item Reactions to questions asked at a single level $a$ identify $w_a=\theta(1+\gamma a)$ and nothing more: all pairs $(\theta',\gamma')$ with $\theta'(1+\gamma'a)=w_a$ generate the same data. Questions asked at rest ($a=0$) identify $\theta$ and carry no information about $\gamma$.
\item Reactions at two levels $a_1\ne a_2$ identify both parameters: $\theta=(a_2w_{a_1}-a_1w_{a_2})/(a_2-a_1)$ and $\gamma=(w_{a_2}-w_{a_1})/(a_2w_{a_1}-a_1w_{a_2})$. With $k_i$ questions at level $a_i$, the determinant of the Fisher information matrix for $(\theta,\gamma)$ is $k_1k_2\,\iota_1\iota_2\,c_0^4\,\theta^2\,(a_2-a_1)^2$, where $\iota_i=\rho'(c_i)^2/[\rho(c_i)(1-\rho(c_i))]$ and $c_i=c_0w_{a_i}$.
\item Consider a \emph{priming} question, an unneeded question asked at rest, which raises the level to $r$, and three kinds of measurement question: at rest; immediately after a priming question (level $r$); and after a priming question and one quiet period (level $r^2$). With $w_0=\theta$, $w_1=\theta(1+\gamma r)$, and $w_2=\theta(1+\gamma r^2)$, the three parameters are identified by $\theta=w_0$, $r=(w_2-w_0)/(w_1-w_0)$, and $\gamma=(w_1-w_0)/(w_0r)$.
\end{enumerate}
\end{Proposition}

We call $w_a$ the \emph{effective multiplier} at level $a$: the factor by which the cost of a question at that level exceeds $c_0$. The Fisher information matrix measures how precisely the data pin down the parameters. For two parameters it is a $2\times2$ matrix; its inverse is a lower bound on the covariance matrix of any unbiased estimator (the Cram\'er--Rao bound), so a larger determinant means a smaller joint uncertainty, and a zero determinant means that some combination of the parameters cannot be estimated at all. The quantity $\iota_i$ is the information that one reaction carries about the cost $c_i$ of the question. In (b) the determinant is proportional to $(a_2-a_1)^2$: the levels must differ, and greater separation helps, provided the reactions at both levels remain informative. The terms $\iota_i$ also depend on the levels. For the logistic reaction model of
Section~\ref{sub_sec:learning}, $\rho' = \zeta\rho(1-\rho)$, so $\iota_i = \zeta^2\rho(c_i)\bigl(1-\rho(c_i)\bigr)$, which is close to zero at a level where a negative reaction is almost certain or almost never occurs; this can outweigh the gain from separation. In (c) the level of each measurement question depends on $r$, which is unknown, but its position in the sequence of questions is known, and the decay between the second and the third kind reveals $r$.

\begin{proof}
(a) Since $\rho$ is known and strictly increasing, the frequency of negative reactions at a level determines $c$ uniquely, and hence $w_a=c/c_0$. Conversely, the probability of every reaction at level $a$ is $\rho(c_0w_a)$, so the distribution of the data depends on $(\theta,\gamma)$ only through $w_a$, and pairs with the same $w_a$ cannot be told apart. At $a=0$, $w_0=\theta$ does not involve $\gamma$.

(b) The two equations $w_{a_i}=\theta+\theta \gamma a_i$, $i=1,2$, are linear in $\theta$ and $\theta\gamma$; since $a_1\ne a_2$ they have the unique solution given. For the Fisher information, one reaction at level $a_i$ is a Bernoulli variable with success probability $\rho(c_i)$. Its information about $c$ is $\iota_i$, and by the chain rule its information matrix for $(\theta,\gamma)$ is $\iota_iv_iv_i^\top$, where $v_i=(\partial c_i/\partial\theta,\partial c_i/\partial\gamma)=(c_0(1+\gamma a_i),\,c_0\theta a_i)$. Reactions are independent, so the information matrix of all questions is the sum $k_1\iota_1v_1v_1^\top+k_2\iota_2v_2v_2^\top$, a sum of two matrices of rank one. Its determinant is $k_1k_2\iota_1\iota_2\,(\det[v_1\;v_2])^2$, and $\det[v_1\;v_2]=c_0(1+\gamma a_1)c_0\theta a_2-c_0\theta a_1c_0(1+\gamma a_2)=c_0^2\theta(a_2-a_1)$.

(c) By (a), each kind of measurement question identifies its effective multiplier. Then $w_0=\theta$; $w_1-w_0=\theta\gamma r$ and $w_2-w_0=\theta\gamma r^2$, whose ratio is $r$; and $\gamma=(w_1-w_0)/(w_0r)$.
\end{proof}

Two consequences follow. Separating tolerance from growth requires questions at clearly different annoyance levels, and separating growth from recovery requires varying the spacing after an unneeded question. The second consequence is less obvious. An assistant that behaves optimally is a poor experimenter: with a precise detector it asks mostly at low annoyance, where reactions say little about $\gamma$. In the running example (Section~\ref{sec:model}), in a long simulated run of the optimal rule, $55\%$ of its questions are asked at $a<0.05$ and $90\%$ at $a<0.64$. After 1000 questions with highly informative reactions, the asymptotic standard error of $\gamma$ (true value $0.25$) is $0.39$, against $0.13$ and $0.07$ for designs that place half of the questions at rest and half at $a=2$ or $a=5$. Reaching such levels requires asking unneeded questions on purpose, which is a cost of the measurement.

\subsection{Remarks on the Learning Results}

Lock-out is a property of the belief-averaged learner, not of Bayesian learning as such. A Bayes-optimal rule for an unknown type treats the belief as part of the state and counts the information that a question brings. It too may stop asking, but only when the information is not worth its cost: incomplete learning can be optimal~\cite{easley1988controlling,schmit2018abandonment}. The belief-averaged learner can stop even when the information is worth its cost, because it ignores the value of what a question teaches. We do not compute the Bayes-optimal rule; its state includes the belief, a point in a space of dimension $|H|-1$, and it is intractable in general. Our interest is in the belief-averaged learner because it is what one gets by averaging the known-type rules over the belief, and Theorem~\ref{thm:lockout} says when that simple construction fails.

Theorems~\ref{thm:lockout} and \ref{thm:regret} do not cover all cases. There are three. (A) The prior satisfies the lock-out condition, Equation~\eqref{eq:lockout}: by Theorem~\ref{thm:lockout} the learner never asks. (B) There is a signal under which every type asks at rest, Assumption~\ref{ass:learn}(iv): by Theorem~\ref{thm:regret} regret is bounded for every prior. (C) Some type would never ask at rest, but the prior does not lock the learner out at the start. The learner then begins by asking. Its belief may later move toward the type that never asks, and it may then be locked out late. Neither theorem covers this case. An example is a set of six types, one of them very sensitive ($\theta=16$), with a uniform prior; Section~\ref{sub_sec:learning} simulates it. The constant $C$ in Theorem~\ref{thm:regret} is not small: it grows without bound as reactions become less informative ($\delta\to0$). The simulations with weakly informative reactions in Section~\ref{sub_sec:learning} show that this is not an artifact of the proof.

Finally, the proofs use twice that recovery is deterministic. First, annoyance decays by a known factor in every quiet period, so in Step 3 of the proof of Theorem~\ref{thm:regret} the waiting time $t_0$ until the level is near rest is fixed. Second, the learner can compute the level from the history, so the level need not be observed separately. With random recovery (Appendix~\ref{app:capped}) both fail: the waiting time is random, and the level must be observed or tracked by a belief. This extension is open (Section~\ref{sec:discussion}).

\section{Numerical Study}\label{sec:numerics}

The theory says when the static rule can fail, but not how often or by how much. This section measures both on a grid of parameter values taken from published measurements where they exist and assumed where they do not. Section~\ref{sec:calibration} gives the values and their sources, and Section~\ref{sec:method} the method. Section~\ref{sec:when} reports how often and how much the price of future annoyance matters, and compares rate limiters. Section~\ref{sec:miscal_num} evaluates miscalibrated detectors, Section~\ref{sub_sec:learning} simulates the learners of Section~\ref{sec:learning}, including the case that neither theorem covers, and Section~\ref{sec:burden} asks who pays when one policy serves all users. All shares reported below are shares of a grid of parameter values. They are not estimates of how often something happens among real users or deployments.

\subsection{Calibration}\label{sec:calibration}

Table~\ref{tab:params} lists the parameters and where they come from. Each value is either measured, that is, taken from a measurement reported in a cited paper, or assumed, that is, chosen by us without an empirical anchor. The gain from asking is measured on underspecified tasks~\cite{vijayvargiya2026ambigswe,pu2026lhaw}, and the detector error rates and one prevalence are measured as well~\cite{vijayvargiya2026ambigswe,mu2024clarifygpt}. For the cost of a question we chose a range of the same order as the numerical values that four papers used in their own evaluations~\cite{dong2026voi,nguyenhien2026revoir,zhang2026askless,sun2026ppp}. These values are in each paper's own units and are not converted to ours, on which a solved task is worth 1, so the range is a choice informed by practice and not a measurement (see also ``Units'' in Section~\ref{sec:discussion}). The annoyance dynamics have no empirical anchor at all; we assume a range and vary it.

\begin{table}[H]
\caption{Parameters of the numerical study. ``Measured'' values are taken from the cited papers; ``assumed'' values have no empirical anchor. Costs taken from the cited papers are in each paper's own units, not on our scale on which a solved task is worth 1.\label{tab:params}}
\begin{tabularx}{\textwidth}{p{3.1cm}>{\raggedright\arraybackslash}p{3.5cm}L}
\toprule
\textbf{Parameter} & \textbf{Values} & \textbf{Basis}\\
\midrule
Gain from asking, $G$ & 0.08, 0.15, 0.21, 0.31 & measured: difference in success with and without interaction on underspecified tasks~\cite{vijayvargiya2026ambigswe,pu2026lhaw}\\
Detector $(f,n)$ & (0.03, 0.18), (0.06, 0.12), (0.08, 0.44), (0.24, 0.09), (0.93, 0.06) & measured~\cite{vijayvargiya2026ambigswe,mu2024clarifygpt}; the second pair is derived from reported precision and recall\\
Prevalence, $p$ & 0.10, 0.33, 0.50 & 0.33 measured on one benchmark with human labels~\cite{mu2024clarifygpt}; others assumed\\
Base cost, $c_0$ & 0.002, 0.01, 0.02, 0.05, 0.10 & assumed; same order as the values used in~\cite{dong2026voi,nguyenhien2026revoir,zhang2026askless,sun2026ppp}\\
User multiplier, $\theta$ & 0.25, 1, 4 & assumed\\
Growth, $\gamma$ & 0.10, 0.25, 0.50 & assumed\\
Retention, $r$ & 0.5, 0.8, 0.9, 0.95, 0.98 & assumed\\
Scrutiny penalty, $\sigma$ & 0, 0.02 & effect measured~\cite{zheng2026clear}; size assumed\\
Discount, $\beta$ & 0.99 & assumed\\
\bottomrule
\end{tabularx}
\end{table}

Table~\ref{tab:evidence} gives the measurements behind $G$ and the detectors. The benefit is the difference between the success rate with and without interaction on underspecified tasks. In~\cite{vijayvargiya2026ambigswe} interaction was compulsory in the condition with interaction, so this difference is a gain per task on which a question is asked. That is how $G$ enters the model, and the miss rate of the detector is applied separately. The detector rates come from a second experiment in the same paper, in which the agent chose whether to interact; they are its rates of interacting on fully specified and on underspecified inputs. The ClarifyGPT detector~\cite{mu2024clarifygpt} is reported by precision and recall. Its miss rate is $n=1-\text{recall}$, and its false-alarm rate follows from Bayes' rule as $f=\text{recall}\cdot p\,(1-\text{precision})/[\text{precision}\cdot(1-p)]$, with the prevalence $p=0.33$ of the same benchmark.

\begin{table}[H]
\caption{Published measurements used for calibration. Success rates are in percent; those of~\cite{vijayvargiya2026ambigswe} are from Figure 3 in that paper. The values of~\cite{pu2026lhaw} are Pass@3 on 100 MCP-Atlas tasks: a task counts as solved if at least one of three attempts meets 75\% of its checkpoints. Tasks were kept only if each reference model, Claude Opus 4.5 among them, solved them at least once when fully specified, which favors a high rate for that model.\label{tab:evidence}}
\begin{tabularx}{\textwidth}{>{\raggedright\arraybackslash}p{4.9cm}CCCC}
\toprule
\textbf{Source and Model} & \textbf{No Question} & \textbf{With Questions} & \textbf{Full Specification} & \textbf{Gain $G$}\\
\midrule
\cite{vijayvargiya2026ambigswe} Claude Sonnet 4 & 40.0 & 61.4 & 68.0 & 0.21\\
\cite{vijayvargiya2026ambigswe} Claude Sonnet 3.5 & 24.2 & 39.6 & 49.4 & 0.15\\
\cite{vijayvargiya2026ambigswe} Claude Haiku 3.5 & 15.4 & 26.8 & 33.8 & 0.11\\
\cite{vijayvargiya2026ambigswe} Qwen 3 Coder & 45.6 & 53.8 & 64.6 & 0.08\\
\cite{pu2026lhaw} Claude Opus 4.5 & 47 & 78 & 100 & 0.31\\
\midrule
\textbf{Detector} & \multicolumn{2}{c}{\textbf{False-Alarm Rate $f$}} & \multicolumn{2}{c}{\textbf{Miss Rate $n$}}\\
\midrule
\cite{vijayvargiya2026ambigswe} Sonnet 4, strong prompt & \multicolumn{2}{c}{0.03} & \multicolumn{2}{c}{0.18}\\
\cite{vijayvargiya2026ambigswe} Sonnet 4, neutral prompt & \multicolumn{2}{c}{0.08} & \multicolumn{2}{c}{0.44}\\
\cite{vijayvargiya2026ambigswe} Sonnet 3.5, moderate prompt & \multicolumn{2}{c}{0.24} & \multicolumn{2}{c}{0.09}\\
\cite{vijayvargiya2026ambigswe} Llama 3.1, strong prompt & \multicolumn{2}{c}{0.93} & \multicolumn{2}{c}{0.06}\\
\cite{mu2024clarifygpt} ClarifyGPT with GPT-4 & \multicolumn{2}{c}{0.06} & \multicolumn{2}{c}{0.12}\\
\bottomrule
\end{tabularx}
\end{table}

Several caveats apply. The first concerns what $G$ measures. It is a gain per task, and not per question: an interaction in that benchmark may contain several questions, and it changes the agent's later work. We use these task-level gains as plausible values of the benefit of one question. They are not measurements of it.

The second concerns the comparability of the sources. The grid crosses gains and detectors freely and does not pair a model's gain with that model's own detector. Qwen 3 Coder, for one, never chose to interact in the second experiment, and its gain serves only as a low value of $G$. The Llama detector flags 93\% of fully specified tasks, which makes it an always-ask rule in all but name; we keep it as an extreme case. The largest gain comes from a different benchmark with a different measure of success, on tasks selected in part by that model's own success~\cite{pu2026lhaw}, so it may overstate the gain. The Haiku gain of 0.11 lies inside the range but is not a grid value. The Sonnet 4 rates are not fully comparable with each other or with those of the other models: without interaction, Sonnet 4 was evaluated on 100 of the 500 instances, and Sonnet 4 and Qwen 3 Coder were allowed 100 turns where the other models had 30~\cite{vijayvargiya2026ambigswe}. Finally, the success rates of~\cite{vijayvargiya2026ambigswe} in Table~\ref{tab:evidence} are the values printed in Figure 3 in that paper. One sentence of its text quotes other rates with interaction for two of the models (41.8\% and 46\%); we follow the figure, with which the ratios quoted elsewhere in its text agree.

The third concerns statistical uncertainty. With 100 instances the standard error of a 40\% success rate is about five percentage points, so the baseline gain $G=0.21$ is uncertain by roughly $\pm0.05$; the grid covers 0.08 to 0.31.

\subsection{Method}\label{sec:method}

The grid is the full factorial product of the values in Table~\ref{tab:params}: four gains, five detectors, three prevalences, five base costs, three user multipliers, three growth rates, and five retentions, $4\times5\times3\times5\times3\times3\times5=13{,}500$ scenarios. The penalty $\sigma$ is not part of the grid; it defines one of four \emph{variants} of the model, each solved on the whole grid: only unneeded questions annoy ($q_s=1-p_s$, the main variant); every question annoys ($q_s\equiv1$); only unneeded questions annoy, with $\sigma=0.02$; and only unneeded questions annoy, with a \emph{late-rising} cost $\varphi(a)=1+\gamma\max\{0,a-2\}$, which stays flat until two unneeded questions' worth of annoyance has built up. All variants use $\sigma=0$ except the third.

The annoyance level is continuous, so we discretize it. The level is restricted to $241$ equally spaced points of $X$. After a decision, the next level, $\up(a)$ or $\dn(a)$, usually falls between two grid points; its probability is split between these two points in proportion to how close each is (linear interpolation). The result is again an MDP, now with finitely many states. We use 241 points for speed; nothing in the theory fixes this number, and the check below justifies it. The step is $\bar a/240$, so the spacing between grid points is largest when retention is high. The finer grid of 961 points divides each interval of the coarse grid into four, so that it contains every point of the coarse grid. We solve the finite problem by policy iteration: the current rule is evaluated exactly, by solving a linear system for its cost from every state; it is then improved by applying, in every state, the threshold test of Proposition~\ref{prop:threshold} with the value just computed; and the two steps are repeated until the rule no longer changes. With finitely many states this ends after finitely many steps at an optimal rule, and because each evaluation is exact, the result carries no iteration error. Refining the grid to 961 points changes the optimal cost by at most $0.47\%$ and no share reported below by more than $0.2$ percentage points (details in Appendix~\ref{sec:checks}).

Costs are reported per task, starting from $a_0=0$: the cost of a rule is its normalized discounted cost $(1-\beta)J(a_0)$. Because the discount weights $(1-\beta)\beta^t$ sum to one, this reads as a cost per task, and unlike a long-run average it accounts for the start at rest. We compare a rule with the optimal rule by its \emph{relative excess}, $100\,(J_{\text{rule}}/J_{\text{opt}}-1)\%$. We call a rule \emph{optimal} in a scenario when its relative excess is below $0.01\%$, a tolerance that absorbs numerical noise of the solver; ``more than $1\%$ worse'' and ``more than $5\%$ worse'' mean relative excesses above $1\%$ and $5\%$. A difference between two percentages is measured in \emph{percentage points}. The distributions of the relative excess across scenarios are very skewed, with a few very large values, so we summarize them mainly by medians and upper percentiles.

Three comparison rules appear throughout. The static rule was defined in Section~\ref{sec:structure}. \emph{Ask-on-flag} asks exactly when the detector flags. The best \emph{state-blind} rule is the best of never asking, ask-on-flag, and always asking, chosen knowing, for each scenario, which of the three is best. It is an oracle among three rules, not a rule that could be deployed as it stands. The scripts that produce every table and figure are provided as ancillary files with this arXiv submission.

\subsection{When Does the Price of Future Annoyance Matter?}\label{sec:when}

\begin{figure}[H]
\includegraphics[width=0.98\textwidth]{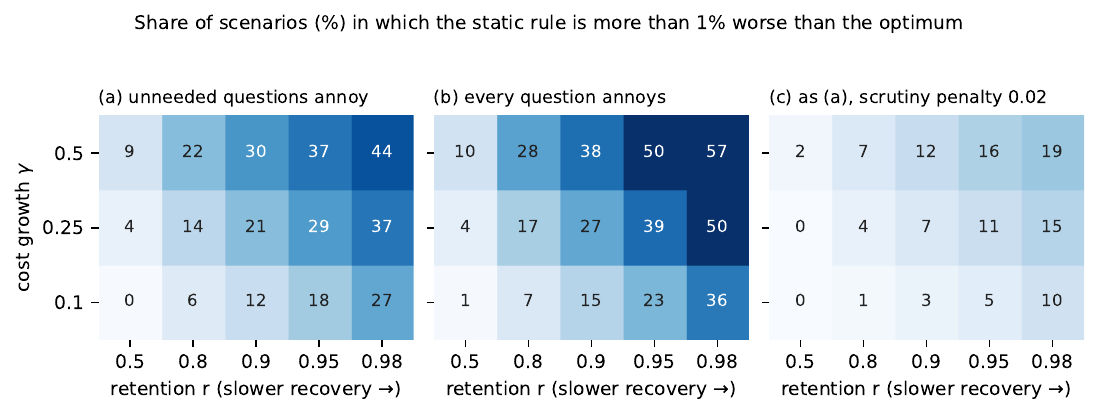}
\caption{Share of scenarios (\%) in which the static rule is more than 1\% worse than the optimal rule, by retention $r$ and cost growth $\gamma$. (\textbf{a}) Only unneeded questions annoy. (\textbf{b}) Every question annoys. (\textbf{c}) As (a) with scrutiny penalty $\sigma=0.02$. Each cell aggregates 900 scenarios.\label{fig:sensitivity}}
\end{figure}

Table~\ref{tab:grid} reports the four variants on the full grid, and Figure~\ref{fig:sensitivity} shows the dependence on retention and growth.

\begin{table}[H]
\caption{Relative excess cost over the optimum across the 13,500 scenarios of each variant. ``Opt.'' (optimal): share of scenarios with an excess below 0.01\%. ``Med.'': median excess. ``Cert.'' (certified): share in which Corollary~\ref{cor:explicit} certifies the static rule in advance (linear cost only).\label{tab:grid}}
\begin{tabularx}{\textwidth}{p{3.5cm}p{2.5cm}CCCCC}
\toprule
\textbf{Variant} & \textbf{Rule} & \textbf{Opt.} & \textbf{>5\% Worse} & \textbf{Med.} & \textbf{90th Pct.} & \textbf{Cert.}\\
\midrule
\multirow[m]{3}{=}{Unneeded questions annoy} & Static & 71.3\% & 11.9\% & 0.0\% & 6.4\% & 59.5\%\\
 & Best state-blind & 77.2\% & 7.1\% & 0.0\% & 2.9\% & \\
 & Ask-on-flag & 33.5\% & 54.9\% & 10.8\% & 503\% & \\
\midrule
\multirow[m]{3}{=}{Every question annoys} & Static & 62.7\% & 9.8\% & 0.0\% & 4.9\% & 56.1\%\\
 & Best state-blind & 68.8\% & 11.1\% & 0.0\% & 5.6\% & \\
 & Ask-on-flag & 26.8\% & 59.2\% & 18.4\% & 590\% & \\
\midrule
\multirow[m]{3}{=}{Unneeded, $\sigma=0.02$} & Static & 83.8\% & 2.1\% & 0.0\% & 0.4\% & 70.3\%\\
 & Best state-blind & 85.0\% & 2.6\% & 0.0\% & 0.4\% & \\
 & Ask-on-flag & 46.8\% & 42.3\% & 0.3\% & 267\% & \\
\midrule
\multirow[m]{3}{=}{Unneeded, late-rising cost} & Static & 76.6\% & 13.0\% & 0.0\% & 8.0\% & --\\
 & Best state-blind & 77.4\% & 9.6\% & 0.0\% & 4.7\% & \\
 & Ask-on-flag & 31.4\% & 57.6\% & 14.4\% & 510\% & \\
\bottomrule
\end{tabularx}
\end{table}

The static rule is optimal in most scenarios. This is because in most scenarios no loss of assuming falls in the band of Corollary~\ref{cor:band}. In the main variant Corollary~\ref{cor:explicit} certifies it in advance in $59.5\%$ of the scenarios, against $71.3\%$ in which it is optimal; Table~\ref{tab:grid} gives the corresponding shares for the other variants.

Among the simple rules, never asking is optimal in $21\%$ of the scenarios of the main variant, ask-on-flag in $34\%$, and always asking in $23\%$. Where never asking or always asking is optimal, the static rule coincides with it in every such scenario. Ask-on-flag is different. In $21\%$ of the scenarios in which it is optimal the static rule is not, because it also asks on unflagged tasks at low annoyance.

Where the price of future annoyance matters, the speed of recovery matters most. In the main variant the static rule is more than $5\%$ worse in $0.4\%$ of scenarios at $r=0.5$ and in $21.0\%$ at $r=0.98$. By growth, the shares are $6.4\%$, $12.3\%$, and $16.9\%$ for $\gamma=0.10$, $0.25$, and $0.50$. By the user's tolerance, they are $16.9\%$, $12.4\%$, and $6.3\%$ for $\theta=0.25$, $1$, and $4$: the static rule fails least often for the most sensitive users, whose questions are expensive enough that it rarely asks without need. By detector, the share is lowest ($8.6\%$) for the Llama detector, which flags almost every task, and highest ($14.4\%$) for Sonnet 4 with the strong prompt, which has the fewest false alarms. The form of recovery matters too. In a second formulation with a capped annoyance level and random recovery, the static rule is more than $5\%$ worse in $19\%$ to $44\%$ of scenarios, 1.7 to 4.5 times the share in the main model (Appendix~\ref{app:capped}). The largest excess in the grid, $38.5\%$, occurs for a tolerant user ($c_0\theta=0.0025$) with the ClarifyGPT detector, $G=0.15$, $p=0.5$, steep growth ($\gamma=0.5$), and slow recovery ($r=0.98$).

Relative excess overstates what is at stake in absolute terms. Recall that a solved task is worth 1. Among the main-variant scenarios in which the static rule is more than $5\%$ worse, its median excess cost is 0.002 per task, the 90th percentile is 0.006, and the largest value is 0.015. The largest relative excess, $38.5\%$, is 0.004 per task. With a constant penalty of $\sigma=0.02$ on asking, the share of scenarios in which the static rule is more than $5\%$ worse falls from $11.9\%$ to $2.1\%$. We cannot attribute this to reduced scrutiny as such. The penalty raises the cost of every question, and it is at least as large as $c_0\theta$ at 8 of the 15 combinations of the five base costs and three multipliers in the grid; never asking becomes optimal in $28\%$ of scenarios instead of $21\%$.

The best state-blind rule is more than $5\%$ worse in $7.1\%$ of the scenarios of the main variant, against $11.9\%$ for the static rule, which we did not expect. Since it is chosen knowing which of the three rules is best in each scenario, this does not show that observing the current cost is worth little. It does show that using the current cost without its future price can be worse than ignoring the state: a state-blind rule is optimal in $36\%$ of the scenarios in which the static rule is more than $5\%$ worse.

\textit{Rate limiters.} With recovery, annoyance limits the rate of unneeded questions, which makes a limit per window of tasks the natural simple rule to try. We simulated rules of the form ``ask whenever the detector flags, unless $B$ questions have been counted in the last $L$ tasks'', counting either all questions or only those that turned out to be unneeded. Table~\ref{tab:pairs} lists the fourteen pairs $(B,L)$ and the allowed rates $B/L$. They cover rates from one question in 20 tasks to three in five, and several rates appear with both a short and a long window. We also applied the same limits to the static rule in place of ask-on-flag, which gives 56 limiters in all; these enter only the last row of Table~\ref{tab:limiters}. Table~\ref{tab:limiters} shows one fixed pair, three questions in ten tasks, as an example of a moderate limit set without tuning, next to the best pair for each scenario.

\begin{table}[H]
\caption{The fourteen pairs $(B,L)$ of the rate limiters (at most $B$ counted questions in the last $L$ tasks) and the allowed rate $B/L$.\label{tab:pairs}}
\begin{tabularx}{\textwidth}{lCCCCCCC}
\toprule
\boldmath{$(B,L)$} & (1,2) & (1,3) & (1,5) & (1,10) & (1,20) & (2,5) & (2,10)\\
\textbf{Rate} & 0.50 & 0.33 & 0.20 & 0.10 & 0.05 & 0.40 & 0.20\\
\midrule
\boldmath{$(B,L)$} & (2,20) & (3,5) & (3,10) & (3,20) & (5,10) & (5,20) & (8,20)\\
\textbf{Rate} & 0.10 & 0.60 & 0.30 & 0.15 & 0.50 & 0.25 & 0.40\\
\bottomrule
\end{tabularx}
\end{table}

We simulated the limiters on two samples of 230 scenarios each: one drawn from the scenarios of the main variant in which the static rule is more than $1\%$ worse than the optimum, and one drawn from the whole grid. The scenarios were drawn at random. Their number was set by computing time. With 230 scenarios, a share in Table~\ref{tab:limiters} has a sampling error of about three percentage points. Each scenario was simulated for 500 tasks, after which less than $1\%$ of the discounted weight remains ($0.99^{500}<0.01$), in 300 simulated sessions, a number chosen so that the Monte Carlo standard error of an excess is about one percentage point. All rules were run on the same random tasks, so that differences between rules are not blurred by differences in the tasks they meet.

\begin{table}[H]
\caption{Excess cost of rate limiters over the optimal rule (\%), by simulation. Rows three to six are limiters that restrict ask-on-flag, counting all or only unneeded questions. ``Best per scenario'' selects $(B,L)$ separately for each scenario, knowing which pair is best, and is therefore optimistic. The last row is an oracle of the same kind over all 56 limiters, including those that restrict the static rule, together with the static rule and ask-on-flag.\label{tab:limiters}}
\setlength{\tabcolsep}{3pt}
\begin{tabularx}{\textwidth}{p{5.8cm}CCCC}
\toprule
 & \multicolumn{2}{>{\centering\arraybackslash}p{3.2cm}}{\textbf{230 Scenarios Where the Static Rule Is >1\% Worse}} & \multicolumn{2}{>{\centering\arraybackslash}p{3.2cm}}{\textbf{230 Scenarios from the Whole Grid}}\\
\cmidrule(lr){2-3}\cmidrule(lr){4-5}
\textbf{Rule} & \textbf{Median} & \textbf{>5\% Worse} & \textbf{Median} & \textbf{>5\% Worse}\\
\midrule
Static rule & 5.8 & 54\% & 0.0 & 12\%\\
Ask-on-flag & 2.4 & 41\% & 11.3 & 55\%\\
All questions, $B=3$, $L=10$ & 57.8 & 89\% & 87.3 & 94\%\\
All questions, best per scenario & 19.1 & 67\% & 23.5 & 74\%\\
Unneeded questions, $B=3$, $L=10$ & 6.3 & 54\% & 39.5 & 67\%\\
Unneeded questions, best per scenario & 1.1 & 24\% & 6.0 & 51\%\\
Best of all rules, per scenario & 0.5 & 10\% & 0.0 & 1\%\\
\bottomrule
\end{tabularx}
\end{table}

A limiter that counts all questions performs poorly even when $(B,L)$ is chosen separately for each scenario, because it suppresses needed questions as well. A limiter that counts only unneeded questions does much better, which is in line with the model's premise. No single $(B,L)$ works across scenarios: the best single pair for unneeded questions has a median excess of 3.0\% where the static rule is more than 1\% worse and 15\% on the whole grid. The right rate depends on the user's tolerance, the growth and recovery of annoyance, the detector, and the prevalence, which are the inputs of the optimal rule; choosing the limit therefore takes the same knowledge as the optimal rule does.

How close the best limiter comes to the optimum we cannot say. The median excess of 1.1\% for the best pair per scenario is the smallest of fourteen simulated values, each with a standard error of about one point. Picking the smallest of fourteen noisy estimates favors one that came out low by chance, so this minimum is biased downward, and 1.1\% cannot be told apart from zero. The first sample was also selected on the static rule failing, which favors every alternative to it. The ranking of the two kinds of limiter is not affected by either point. Finally, these comparisons concern limits across tasks under the modeled annoyance dynamics. The budgets studied in~\cite{zhang2026askless} limit the number of questions about one task; with one question per task, the model cannot represent those, and $B=1$ here is a limit across tasks, not within one.

\textit{Baseline.} At the running example of Section~\ref{sec:model}, the optimal rule, the static rule, and ask-on-flag coincide, at a cost of 0.0185 per task, that is, $1.85\%$ of a solved task. Always asking costs $156\%$ more, and never asking costs $274\%$ more, because it misses most ambiguous tasks. The static rule asks only on flags here, because an unflagged task is not worth a question even at rest ($m_{\text{no flag}}=0.018<c(0)=0.02$), and few of the questions on flags are unneeded. Annoyance does not build up: unneeded questions occur in about $2\%$ of tasks ($0.291\times0.069$), which keeps annoyance near $0.18$, far below the level at which the cost of a question changes much. The margin is small, though: the loss of assuming without a flag is only about $10\%$ below the cost of a question at rest. With half the cost of a question, $c_0\theta=0.01$, the static rule also asks on unflagged tasks while annoyance is low, and it costs $10.6\%$ more than the optimum; asking on every flag stays within $0.7\%$.

\subsection{Miscalibration}\label{sec:miscal_num}

\begin{figure}[H]
\includegraphics[width=0.98\textwidth]{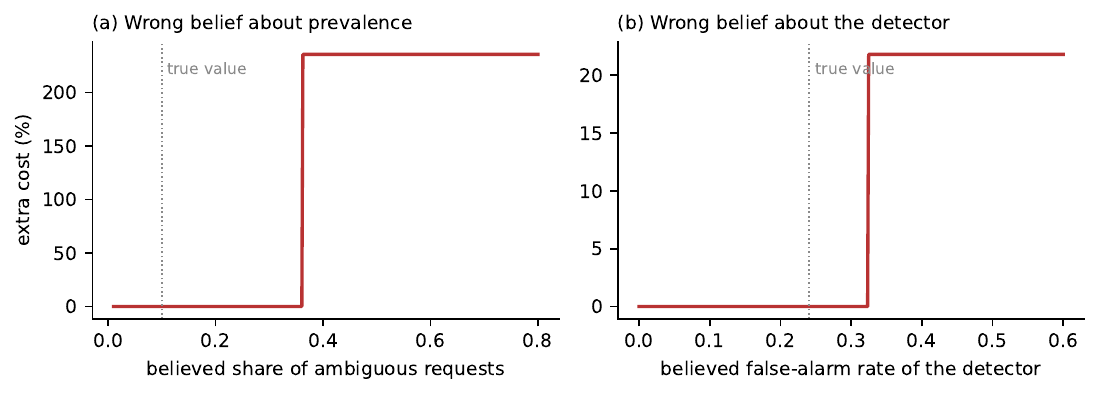}
\caption{Excess cost of a wrong belief in the static case, from Equation~\eqref{eq:miscal}. (\textbf{a}) Belief about the prevalence of ambiguity, for the setting of the fifth row of Table~\ref{tab:miscal} (true value 0.10, detector with false-alarm rate 0.03 and miss rate 0.18, $c=0.02$), over believed values from 0.01 to 0.80. In this range, beliefs up to about 0.36 cost nothing, and higher beliefs cost the 236\% of the table. (\textbf{b}) Belief about the detector's false-alarm rate (true value 0.24, miss rate 0.09, $p=0.10$, $c=0.05$). This setting was chosen because it shows the jump most clearly: in five of the other eight combinations of $p$ and $c$ in the grid, no believed rate between 0 and 0.6 costs anything.\label{fig:miscal}}
\end{figure}

Table~\ref{tab:miscal} evaluates Equation~\eqref{eq:miscal} for wrong beliefs about the detector and about prevalence, and Figure~\ref{fig:miscal} shows the dead zone and the jump.

\begin{table}[H]
\caption{Excess cost of deciding with a wrong belief, relative to the cost of deciding with the correct belief ($G=0.21$). Detectors are given as (false-alarm rate, miss rate). Detector rows use $p=0.33$; prevalence rows use the Sonnet 4 detector with the strong prompt, $(0.03,0.18)$, unless stated. Static columns: from Equation~\eqref{eq:miscal}, for a constant cost $c$. Dynamic columns: the rule that is optimal under the belief, evaluated in the true model with annoyance at the running example's $\gamma=0.25$ and $r=0.9$, for the base cost $c_0\theta$.\label{tab:miscal}}
\setlength{\tabcolsep}{5pt}
\begin{tabularx}{\textwidth}{>{\raggedright\arraybackslash}p{5.2cm}CCCCCC}
\toprule
 & \multicolumn{3}{c}{\textbf{Static,} \boldmath{$c$}} & \multicolumn{3}{c}{\textbf{Annoyance,} \boldmath{$c_0\theta$}}\\
\cmidrule(lr){2-4}\cmidrule(lr){5-7}
\textbf{Belief Versus Truth} & \textbf{0.01} & \textbf{0.02} & \textbf{0.05} & \textbf{0.01} & \textbf{0.02} & \textbf{0.05}\\
\midrule
Believes Sonnet 4 strong $(0.03,0.18)$; truth Sonnet 4 neutral $(0.08,0.44)$ & 0 & +76\% & 0 & +34\% & +3\% & 0\\
Believes Sonnet 4 strong; truth Sonnet 3.5 $(0.24,0.09)$ & 0 & 0 & 0 & +1\% & 0 & 0\\
Believes Sonnet 4 strong; truth Llama $(0.93,0.06)$ & 0 & +14\% & +2\% & +7\% & +1\% & +64\%\\
Believes Sonnet 3.5; truth Sonnet 4 strong & 0 & 0 & 0 & +1\% & 0 & 0\\
Believes $p=0.50$; truth $p=0.10$ & +105\% & +236\% & 0 & +135\% & 0 & 0\\
Believes $p=0.10$; truth $p=0.50$ & +132\% & +37\% & 0 & +19\% & 0 & 0\\
Believes $p=0.33$; truth $p=0.10$; detector Sonnet 3.5 & +102\% & 0 & 0 & 0 & 0 & +20\%\\
\bottomrule
\end{tabularx}
\end{table}

In the static case, every curve of excess cost against the belief is a step function, and each cell of the table is the height of the step at the stated belief. The steps lie at the believed values at which a decision changes. These depend on the cost but not on the true value, since the decision depends only on the belief. For prevalence there are two such values in every combination of true prevalence and cost in the grid: a low one (between 0.002 and 0.011), below which the assistant stops asking even on a flag, and a higher one (between 0.21 and 0.63), above which it also asks without a flag. Which side of each step is costly depends on the true prevalence. Misjudging prevalence is costly in both directions, and at two of the three cost levels. Misjudging the detector costs nothing in nine of twelve cells, because the wrong belief does not move a decision across the cost. The first row shows the dead zone. The believed loss of assuming without a flag is 0.018, and the true one is 0.040. At $c=0.01$ both lie above the cost, so the assistant asks anyway; at $c=0.05$ both lie below it, so it never asks; only at $c=0.02$ do they lie on opposite sides, and there the excess is 76\%. An assistant that takes its detector to miss 18\% of ambiguous tasks, when in fact it misses 44\%, then leaves unflagged tasks unasked that are worth a question. The other two non-zero cells, 14\% and 2\%, occur when the truth is the Llama detector, which flags almost every task.

With annoyance, most cells are again zero or nearly so, but the non-zero cells move (Table~\ref{tab:miscal}, right). The largest change is in the row whose truth is the Llama detector. At $c_0\theta=0.05$ its excess rises from $2\%$ to $64\%$: the assistant asks on every flag, believing flags reliable, and most of these questions are unneeded, so annoyance builds up.

\subsection{Learning} \label{sub_sec:learning}

The theorems of Section~\ref{sec:learning} say when the belief-averaged learner fails or succeeds, but not how large its regret is in practice. The simulations below measure it, cover the case that neither theorem covers, compare the two remedies, and try a prior drawn from the population of users.

We simulate the learner at the running example with five types, $\theta\in\{0.25,0.5,1,2,4\}$, a uniform prior, and the reaction model
\begin{equation*}
\rho_h(a)=\frac{1}{1+\exp(-\zeta\,(c_h(a)-0.03))}.
\end{equation*}
The probability of a negative reaction rises with the cost of the question that was asked; at a cost of $0.03$ half of the users react negatively, and $\zeta$ sets how steeply the probability rises. With highly informative reactions ($\zeta=30$), questions that cost $0.01$, $0.02$, and $0.04$ draw a negative reaction with probabilities $35\%$, $43\%$, and $57\%$. With weakly informative reactions ($\zeta=3.6$) the probabilities are $48\%$, $49\%$, and $51\%$, so a single reaction says very little. Both reaction models are assumed. We simulate 300 users per setting. Regret is the cumulative sum of the gaps $\Delta_t$ of Theorem~\ref{thm:regret}, in units of a solved task: each gap is the extra cost of the learner's action relative to the optimal action at the level where the learner actually is. It is not the difference between the costs of the two rules over the same tasks, since the two rules visit different levels.

At the running example the thresholds on a flag at rest range from $0.006$ for $\theta=0.25$ to $0.083$ for $\theta=4$, all below $m_{\text{flag}}=0.196$. Every type is asked on a flag. The two most tolerant types should also be asked without a flag when annoyance is low: the thresholds at rest are $0.0136$ for $\theta=0.25$ and $0.0174$ for $\theta=0.5$, against $m_{\text{no flag}}=0.0176$. For $\theta=0.5$ this holds only for $a<0.4$ and by a margin of $0.0002$; its regret after 3000 tasks with highly informative reactions is $0.42$. For the types with $\theta\ge1$ the learner's first decisions agree with the optimal ones. Their regret is small and need not be zero, since later changes in the belief can cause deviations: with highly informative reactions it is $0.03$ for $\theta=1$ and zero for $\theta=2$ and $\theta=4$.

\begin{figure}[H]
\includegraphics[width=0.98\textwidth]{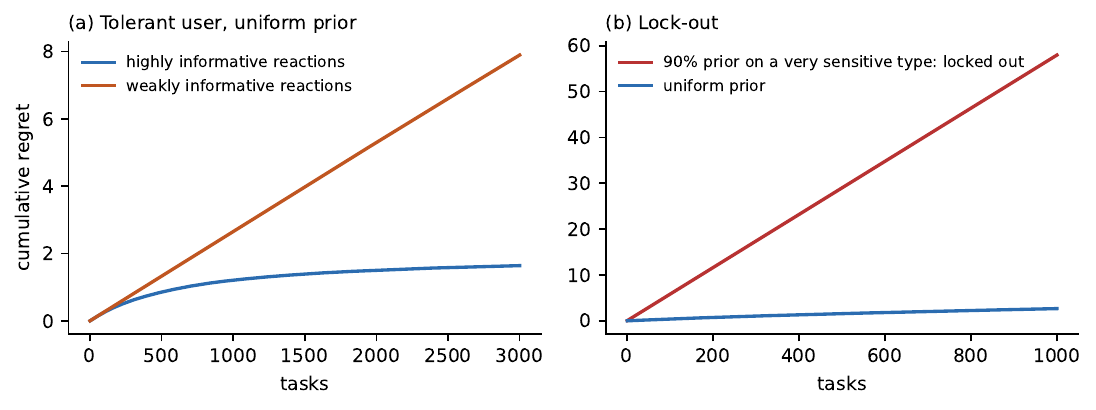}
\caption{Cumulative regret of the belief-averaged learner for the most tolerant user type, averaged over 300 simulated users (1000 for the uniform prior in panel b). (\textbf{a}) Highly and weakly informative reactions with a uniform prior over five types. (\textbf{b}) With a sixth, very sensitive type: prior mass 0.90 on it produces lock-out; a uniform prior does not.\label{fig:learning}}
\end{figure}

The most tolerant type has the largest regret. With highly informative reactions it grows ever more slowly, to $1.64$ after 3000 tasks, and the belief in the true type is $0.95$ at the end. With weakly informative reactions it reaches $7.90$ after 3000 tasks and is still growing almost linearly, and the belief in the true type is only $0.34$ (Figure~\ref{fig:learning}(a)). Both are consistent with Theorem~\ref{thm:regret}, whose constant is large when reactions are weakly informative.

For lock-out we add a sixth type, $\theta=16$, whose threshold on a flag at rest is $0.32>m_{\text{flag}}$. A user with $\theta$ above about $9.8$ should never be asked. By Corollary~\ref{cor:lockout}, prior mass $0.61$ on $\theta=16$ suffices for lock-out. With prior mass $0.90$ the learner asked no question in 1000 tasks, at a regret of $58$ for the most tolerant type and $51$ for $\theta=1$. A uniform prior over the six types does not lock the learner out. Regret after 1000 tasks is then $2.7$ for the most tolerant type and $3.1$ for $\theta=1$ (1000 simulated users; standard errors $0.3$ and $0.4$), and it reaches $17$ for $\theta=4$. This is case (C) of Section~\ref{sec:learning}, which neither theorem covers, and regret varies a good deal from user to user. Figure~\ref{fig:learning}(b) shows the regret curves.

Table~\ref{tab:learners} compares the belief-averaged learner with posterior sampling (Proposition~\ref{prop:ps}). Under the prior that locks out the belief-averaged learner, posterior sampling reduces regret after 3000 tasks from 174 to 2.9 for the most tolerant type and from 152 to 4.5 for the typical type. If the user really is of the very sensitive type, it asks nine questions and incurs regret 1.4. Under a uniform prior over plausible types the picture is mixed. Posterior sampling is better than belief averaging for the tolerant type and worse for the others, and with weakly informative reactions its exploration is costly. Neither learner dominates. Protection against lock-out is bought with unnecessary questions to users who do not want them.

\begin{table}[H]
\caption{Cumulative regret after 3000 tasks for the belief-averaged learner (BA) and posterior sampling (PS), by true user type (300 simulated users per cell). Standard errors are at most 0.08 in the first block and 0.32 in the second; in the third they are 0.35, 0.51, 2.16, and 0.02 for PS, and the BA values are deterministic.\label{tab:learners}}
\begin{tabularx}{\textwidth}{p{6.6cm}p{1.6cm}CC}
\toprule
\textbf{Setting} & \textbf{True} \boldmath{$\theta$} & \textbf{BA} & \textbf{PS}\\
\midrule
\multirow[m]{3}{=}{Five types, uniform prior, highly informative reactions} & 0.25 & 1.64 & 0.43\\
 & 1 & 0.03 & 0.94\\
 & 4 & 0.00 & 0.24\\
\midrule
\multirow[m]{3}{=}{Five types, uniform prior, weakly informative reactions} & 0.25 & 7.90 & 2.59\\
 & 1 & 0.01 & 10.01\\
 & 4 & 0.00 & 9.79\\
\midrule
\multirow[m]{4}{=}{Six types, prior 0.90 on $\theta=16$, highly informative reactions} & 0.25 & 173.94 & 2.89\\
 & 1 & 152.32 & 4.48\\
 & 4 & 97.84 & 29.71\\
 & 16 & 0.00 & 1.44\\
\bottomrule
\end{tabularx}
\end{table}

\textit{A prior from the population.} The prior need not be arbitrary. Borrowing from interruption management the idea of drawing on similar users to shorten learning for a new one (Section~\ref{sec:related}), suppose the prior for a new user is the distribution of types among earlier users. Table~\ref{tab:popprior} compares this with a uniform prior over the six types in three populations.

\begin{table}[H]
\caption{Cumulative regret after 1000 tasks when the prior for a new user is uniform or equals the distribution of types in the population (highly informative reactions; 1000 simulated users per type). Averages are weighted by the population; the worst-off type is in parentheses. Standard errors are at most 0.2 for the averages and 0.5 for the worst-off type. Populations are distributions over $\theta\in\{0.25,0.5,1,2,4,16\}$.\label{tab:popprior}}
\setlength{\tabcolsep}{5pt}
\begin{tabularx}{\textwidth}{>{\raggedright\arraybackslash}p{7.2cm}CCC}
\toprule
\textbf{Population} & \textbf{Uniform Prior, BA} & \textbf{Population Prior, BA} & \textbf{Population Prior, PS}\\
\midrule
Balanced $(0.10,0.20,0.40,0.20,0.10,0)$ & 5.0 (16.9) & 0.2 (1.6) & 0.4 (0.6)\\
Tolerant-heavy $(0.40,0.30,0.20,0.07,0.03,0)$ & 3.3 (16.9) & 0.5 (1.1) & 0.5 (0.9)\\
Mostly extreme $(0.05,0.05,0.10,0.05,0.05,0.70)$ & 2.0 (16.9) & 14.5 (58.0) & 1.9 (9.2)\\
\bottomrule
\end{tabularx}
\end{table}

When the population contains no very sensitive users, the population prior removes the mass that a uniform prior puts on a type nobody has, and average regret falls from 5.0 to 0.2 and from 3.3 to 0.5. In the third population most users really are of the very sensitive type, so the population prior is accurate on average, and it satisfies the lock-out condition, Equation~\eqref{eq:lockout}. The belief-averaged learner then asks nobody, and the minority who should be asked lose 33 to 58 each. Posterior sampling from the same prior keeps the benefit and removes the lock-out. An accurate population prior therefore helps the average user and, combined with belief averaging, can place the whole burden on a minority. With weakly informative reactions the pattern is the same: population averages of $5.7$, $0.3$, and $2.3$ in the three columns for the balanced population, and $3.3$, $14.5$, and $6.7$ for the mostly extreme one.

\textit{Passive observations.} To illustrate Proposition~\ref{prop:passive}, we add a binary passive observation in every period with
\begin{equation*}
\nu_h(1)=\frac{1}{1+\theta_h^{-\eta/\ln2}}.
\end{equation*}
More sensitive users emit it more often: each doubling of $\theta$ multiplies the odds of the observation by $e^\eta$, and a user with $\theta=1$ emits it with probability $1/2$ for every $\eta$. The parameter $\eta$ sets its strength. The belief-averaged learner starts from the prior with mass $0.90$ on $\theta=16$ (Table~\ref{tab:passive}).

\begin{table}[H]
\caption{Belief-averaged learner with a passive observation of strength $\eta$, from the prior with mass $0.90$ on $\theta=16$: cumulative regret after 3000 tasks and, in parentheses, the mean task at which the first question is asked, among users who were asked at least once (300 simulated users per cell). ``Never'': no user was asked; the learner is locked out. For $\theta = 16$, only $13\%$, $12\%$, and $6\%$ of users are asked at least once for $\eta = 0.05$, 0.2, and 0.5, and their regret rounds to zero. Standard errors of the regret are at most 1.9 for $\eta=0.05$, 0.4 for $\eta=0.2$, and 0.1 for $\eta=0.5$.\label{tab:passive}}
\begin{tabularx}{\textwidth}{p{2.6cm}CCCC}
\toprule
\textbf{True} \boldmath{$\theta$} & \boldmath{$\eta=0$} & \boldmath{$\eta=0.05$} & \boldmath{$\eta=0.2$} & \boldmath{$\eta=0.5$}\\
\midrule
0.25 & 173.9 (never) & 16.4 (218) & 1.4 (16) & 0.3 (5)\\
1 & 152.3 (never) & 29.6 (435) & 1.8 (34) & 0.4 (9)\\
4 & 97.8 (never) & 72.4 (1027) & 7.9 (171) & 1.7 (43)\\
16 & 0.0 (never) & 0.0 (383) & 0.0 (52) & 0.0 (26)\\
\bottomrule
\end{tabularx}
\end{table}

Without the passive observation the learner is locked out. With a passive observation of moderate strength ($\eta=0.2$, for which $\nu_h(1)$ ranges from $0.40$ to $0.69$ over the six types), regret after 3000 tasks falls from 174, 152, and 98 to 1.4, 1.8, and 7.9 for the types $0.25$, $1$, and $4$, and the first question is asked after 16, 34, and 171 tasks on average. These delays are of the order suggested by the heuristic after Proposition~\ref{prop:passive}: the logarithm of the prior odds divided by the divergence per period from the dominant type gives 22, 49, and 204. A very weak passive observation ($\eta=0.05$) still ends lock-out for the tolerant types, but within the horizon it leaves 29\% of the users of type $4$ unasked.

\subsection{Who Pays for a Single Policy?}\label{sec:burden}

Assistants are usually deployed with one asking policy for all users. Here we ask who bears the cost of that choice when there is no learning. We consider five user types, $\theta\in\{0.25,0.5,1,2,4\}$, with population shares $0.10$, $0.20$, $0.40$, $0.20$, and $0.10$, on 972 scenarios: four gains, three detectors (Sonnet 4 with the strong and with the neutral prompt, and Sonnet 3.5), three prevalences, $c_0\in\{0.01,0.02,0.05\}$, three growth rates, and $r\in\{0.8,0.9,0.95\}$. The grid is smaller than that of Section~\ref{sec:when} because each scenario requires 15 policies to be evaluated for 5 types. The candidate single policies are the optimal policies for 15 design values of $\theta$, evenly spaced on a logarithmic scale between $0.25$ and $4$. The \emph{best-on-average} policy is the candidate with the lowest population-weighted cost. The \emph{minimax} policy is the candidate whose worst-off type is least badly off, that is, which minimizes the largest relative excess over the types. In each scenario, the \emph{worst-off type} is the type with the largest relative excess, and each type's excess is measured against its \emph{personalized optimum}, the cost of its own optimal policy. Ask-on-flag is included as a simple and common practice that does not depend on $\theta$. Table~\ref{tab:burden} gives each type's excess cost over its own optimum.

\begin{table}[H]
\caption{Excess cost over the type's own optimum (\%) under a single policy for all users, by user type; 972 scenarios. ``Share above 5\%'': share of scenarios in which the type's excess exceeds 5\%.\label{tab:burden}}
\begin{tabularx}{\textwidth}{>{\raggedright\arraybackslash}p{2.1cm}>{\raggedright\arraybackslash}p{3.2cm}CCCCC}
\toprule
\textbf{Single Policy} & \textbf{Statistic} & \boldmath{$\theta{=}0.25$} & \boldmath{$0.5$} & \boldmath{$1$} & \boldmath{$2$} & \boldmath{$4$}\\
\midrule
\multirow[m]{4}{=}{Best on average} & median & 16.3 & 0.7 & 0.0 & 0.0 & 5.8\\
 & mean & 49.4 & 13.4 & 0.9 & 3.1 & 24.3\\
 & 90th percentile & 153.2 & 46.5 & 2.3 & 11.8 & 73.1\\
 & share above 5\% (\%) & 60 & 40 & 5 & 23 & 51\\
\midrule
\multirow[m]{4}{=}{Minimax} & median & 25.8 & 4.1 & 1.4 & 4.4 & 33.3\\
 & mean & 34.9 & 9.6 & 2.6 & 10.7 & 40.4\\
 & 90th percentile & 83.9 & 25.7 & 7.3 & 30.7 & 89.8\\
 & share above 5\% (\%) & 75 & 47 & 19 & 48 & 78\\
\midrule
\multirow[m]{4}{=}{Ask-on-flag} & median & 4.8 & 0.0 & 0.0 & 0.0 & 2.1\\
 & mean & 98.9 & 37.0 & 15.3 & 20.9 & 60.5\\
 & 90th percentile & 295.5 & 111.9 & 41.7 & 59.2 & 162.2\\
 & share above 5\% (\%) & 50 & 33 & 23 & 28 & 47\\
\bottomrule
\end{tabularx}
\end{table}

Under the best-on-average policy the population cost is a median $6.6\%$ above the personalized optimum, while the worst-off type is a median $52\%$ above its own optimum (90th percentile $153\%$). The burden falls on both ends. The worst-off type is the most tolerant in $55\%$ of scenarios, because it is asked too little, and the most sensitive in $42\%$, because it is asked too much. In absolute terms the amounts are small: the worst-off type loses a median $0.007$ per task, about one solved task in 140 (90th percentile $0.034$, about one in 30). Compared scenario by scenario, the minimax policy lowers the worst-off type's excess by a median of 3.5 percentage points, at the price of raising the population's excess by a median of 1.1 percentage points. It does so by lowering the tail cost of the two most tolerant types and raising the cost of the other three; the median excess rises for every type (Table~\ref{tab:burden}).

This burden does not come from annoyance. When annoyance does not change the cost of a question ($\gamma=0$), so that users differ only in the level of their cost, the worst-off type is a median 62\% above its own optimum (90th percentile 201\%), and it is again the most tolerant or the most sensitive type in most scenarios (108 distinct scenarios, since without growth the retention no longer matters). The population prior of Section~\ref{sub_sec:learning} showed the same pattern with learning: there, too, a policy that serves the average user well placed the cost on a minority.

\section{Discussion}\label{sec:discussion}

\subsection{Main Findings}

The published static rule is the right rule more often than not. It is exactly right when the cost does not depend on history or when no task falls in the band between cost and threshold, and nearly so when the questions it asks are rarely unneeded. Where it is not right, the correction has a simple form: add to the cost of a question the value of the annoyance it may cause, weighted by the probability that the question is unneeded. A question budget is a different instrument. As a budget on the expected discounted number of questions, it amounts to a constant price on every question (Proposition~\ref{prop:budget}), whereas the correction here varies with the state and falls only on questions that may be unneeded. In our simulations limits on all questions performed poorly, and so did fixed limits. A limit on the rate of unneeded questions did much better when tuned to the scenario, although the simulations are too noisy to say how close to the optimum it comes.

How often does the price of future annoyance matter? We cannot give one number. Ignoring it makes the static rule more than 5\% worse in 2\% to 13\% of the scenarios across the variants of Table~\ref{tab:grid}, and in up to 44\% under a different form of recovery (Appendix~\ref{app:capped}). The size therefore depends on the form and speed of recovery, and these have not been measured. What evidence exists is qualitative. Poor questions lower satisfaction, and the effect persists and is partly repaired~\cite{zou2023benefit}, while good questions do not lower it~\cite{zou2023benefit,zheng2026clear}. One relevant controlled study, with 24 participants~\cite{huang2024length}, found that satisfaction did not fall from three to seven clarifying questions; but it varied the length of the conversation, not the number of unneeded questions, so it cannot be used to set the growth and recovery of annoyance. Proposition~\ref{prop:ident} states what a measurement of the annoyance dynamics has to vary: reactions must be observed at clearly different annoyance levels to separate tolerance from growth, and at different spacings after an unneeded question to separate growth from recovery.

Detector quality is a poor guide to whether the price of future annoyance matters. A detector with neither false alarms nor misses would remove it, since flagged questions would never be unneeded and unflagged tasks never worth a question (Corollary~\ref{cor:basic}(c,d)). None of the measured detectors comes close, and in the main variant the static rule fails more often with the two detectors that raise the fewest false alarms, Sonnet 4 with the strong prompt and ClarifyGPT, than with the Llama detector, which flags almost everything. What decides is whether some signal makes a question worth asking at rest although it is usually unneeded, and that depends on the cost of a question and on prevalence as much as on the detector. Published detection rates vary widely across models and prompts~\cite{vijayvargiya2026ambigswe,wu2025humanevalcomm,sturgeon2025hab}; consistency-based detection misses ambiguous tasks on which a model is confidently wrong~\cite{richter2026collapse}, and verbalized confidence tends to be overconfident~\cite{xiong2024confidence}. Proposition~\ref{prop:miscal} shows that what matters is not the error as such. It is whether the assistant's belief about its detector, and about how common ambiguity is, puts a decision on the wrong side of the threshold.

\subsection{Use in Practice}

For a developer, the model's first use is diagnostic. Corollary~\ref{cor:explicit} gives a condition, checkable in advance, under which the static rule can be kept, and Section~\ref{sec:numerics} shows how that depends on the cost of a question and on how fast annoyance fades. Where it cannot be kept, the correction is cheap to apply. For a given user, $\lambda$ is a function of one variable that can be computed offline in milliseconds, and at run time the assistant only adds $q_s\lambda(a)$ to the cost of a question. The expensive part is knowing how annoyance grows and recovers, which is a matter of measurement (Proposition~\ref{prop:ident}). The lock-out mechanism is not specific to the optimal rule. A belief-averaged learner that uses the static rule can also become locked out, under the condition of Theorem~\ref{thm:lockout} with $c_h(0)$ in place of $\tau_{h,s}(0)$; the proof of Theorem~\ref{thm:lockout} uses only that the rule compares $m_s$ with a belief average of thresholds at rest.

The learning results and the burden results describe one problem from two sides. An assistant that is too sure a user dislikes questions will not ask and will not find out (Theorem~\ref{thm:lockout}). A prior taken from the population of users shortens learning and lowers average regret. But when most users are sensitive, such a prior locks out the tolerant minority, although it is correct. This is the learning counterpart of the finding that a single policy burdens the users at the ends of the tolerance range. Individual differences in the cost of interruptions are documented~\cite{mark2008cost,ho2020quick}, so the minority exists. Three safeguards follow from the analysis: excluding types that no user has, sampling from the posterior at the price of some unnecessary questions (Proposition~\ref{prop:ps}), and using passive observations that arrive without asking, which turn lock-out into a delay (Proposition~\ref{prop:passive}). Personalizing the asking policy is therefore also a matter of how costs are distributed. How it is done matters most for the least typical users.

\subsection{Extensions and Limitations}

We take the cost of a question to depend on the user's annoyance but not on the moment at which it is asked. Work on interruption management (Section~\ref{sec:related}) shows that the moment matters and can be predicted from the user's work state. A natural extension lets the cost be $\omega_t\,c(a)$ with an observed work-state factor $\omega_t$, taking finitely many positive values, drawn each period together with the signal. Lemma~\ref{lem:monotone}, Proposition~\ref{prop:threshold}, and Proposition~\ref{prop:pdl} then hold with the same proofs, and the rule becomes ``ask if $m_s>\omega_t\,c(a)+q_s\lambda(a)$'', which combines whether to ask with when. The concavity in Theorem~\ref{thm:concave}(a) also carries over, with $\kappa \gamma$ in the bound on the slope of the value function multiplied by the largest value of $\omega_t$, and part (b) then concerns a count of questions weighted by $\omega_t$. We have not examined the remaining results, the option of deferring a question to a better moment, or the size of the effect. This is left to future work.

We value every solved task at 1 and measure the benefit of asking as an absolute gain in success. This is a convention, and not the only reasonable one. Tasks differ in stakes, partially correct results have some value, and the benefit could be measured relative to performance under a complete specification. The theory is unaffected, since these choices enter only through $m_s$. The numerical results would change, and other valuations should be explored. The base costs $c_0$ are a choice of the same kind: they are of the same order as values used in other papers, which are in those papers' own units and were not converted (Section~\ref{sec:calibration}).

The main limitation is that there is no user data in this paper. The annoyance dynamics, the user types, the reaction model, the passive observation and its independence across periods, and the size of the scrutiny penalty are assumed, and the discount factor is fixed at $\beta=0.99$. That only unneeded questions annoy is a modeling choice and not an established behavioral regularity. Needed questions can tire a user too, and an unneeded one is sometimes welcome; the every-question variant covers the first possibility and not the second. Recovery is deterministic and common to all users; random recovery in the learning results is open. The growth rate $\gamma$ and the retention $r$ are known to the assistant, and when the probability that a question annoys depends on more than the answer, the annoyance increment $\xi_t$ is assumed to be observed. The user's tolerance is learned only among finitely many known types, and the learning results assume that reactions are informative at every annoyance level and that their distribution is known for each type. Users never leave: annoyance only makes later questions costlier. Abandonment, as in~\cite{schmit2018abandonment}, where crossing a tolerance threshold ends the relationship, is a natural extension. Tasks are independent, with one binary source of ambiguity and correct answers, although recovery of full performance after asking is incomplete in practice~\cite{vijayvargiya2026ambigswe} and users sometimes answer incorrectly~\cite{zou2020empirical}. For posterior sampling we prove consistency but no regret bound, and we do not compare the learners with the Bayes-optimal rule for the belief-state problem. We do not analyze drifting users or unknown growth and recovery, for which estimation methods from satiation models~\cite{leqi2021rebounding} are a natural starting point. The option of acting and stating the assumption, with correction by the user afterward~\cite{nguyenhien2026revoir,wu2026assumptionminer}, is not modeled. Conjecture~\ref{conj:cutoff} is open.

\section{Conclusions}

We formulated the decision to ask or assume as a Markov decision process in which unneeded questions raise a recoverable annoyance state. The optimal rule equals the static value-of-information rule plus a non-negative, state-dependent price of future annoyance. The model contains the static rule as a special case and shows how question budgets differ from it. It yields exact expressions for the cost of the static rule and of miscalibrated beliefs, an exact condition for lock-out of a learning assistant, and a sufficient condition for bounded action-gap regret; posterior sampling and passive observations remove lock-out, each at a price.

Numerically, the static rule is within $0.01\%$ of optimal in 63\% to 84\% of the scenarios of a grid whose annoyance dynamics are assumed. The price of future annoyance matters when questions are cheap enough to be asked on tasks that mostly do not need them, and when annoyance grows steeply and fades slowly. A single policy for all users burdens both the tolerant and the sensitive, and this burden remains when annoyance does not change the cost of a question.

The main open question is empirical: how annoyance from unneeded questions accumulates and how it recovers. The model says what such a study has to do. Tolerance can be separated from growth only if questions are asked at clearly different annoyance levels, and growth from recovery only if the spacing after an unneeded question is varied (Proposition~\ref{prop:ident}). An assistant that already behaves well will not produce these data by itself, because it asks mostly when the user is at rest; the measurements have to be designed.


\section*{Code Availability}
The Python code that produces all numerical results, tables, and figures (a model library and nineteen scripts, with a description of each), together with its printed output and the random seeds, is provided as ancillary files with this arXiv submission. A README file maps every table and figure to the script that produces it. No data from human participants were collected; the calibration uses values reported in the cited publications.

\section*{Funding}
This research received no external funding.

\section*{Acknowledgments}
During the preparation of this study, the author used Claude (Anthropic; the model Claude Opus 5.5) to assist with literature discovery, to draft the Python scripts for the numerical experiments, and for pre-submission manuscript review and language editing. All code outputs and text were independently verified and edited by the author, who takes full responsibility for the content of this publication.

\section*{Conflicts of Interest}
The author declares no conflicts of interest.

\appendix
\setcounter{table}{0}
\renewcommand{\thetable}{A\arabic{table}}
\renewcommand{\theHtable}{A\arabic{table}}
\appendix
\section{A Capped Model with Random Recovery}\label{app:capped}

How much do the quantitative results depend on the assumed form of recovery? To find out, we solved a second formulation on the same parameters. The annoyance level is an integer $a\in\{0,\dots,K\}$. A question that annoys raises it by one, up to the cap $K$. In a period without an annoying question the level falls by one with probability $\upsilon\in\{0.2,0.5,0.9\}$, and otherwise stays. The cost is $c(a)=c_0\theta(1+\gamma a)$, with $\sigma=0$. The maps $\up$ and $\dn$ are replaced by these random transitions, and the price of future annoyance becomes $\lambda(a)=\beta\,\{\E[W(a_{t+1})\mid a_t=a,\text{annoying question}]-\E[W(a_{t+1})\mid a_t=a,\text{no annoying question}]\}$. Lemma~\ref{lem:monotone}, Proposition~\ref{prop:threshold}, and Proposition~\ref{prop:pdl} hold for this model with the same proofs, since both transition kernels are stochastically increasing in $a$: from a higher level now, every level or more is at least as likely next.

The scenarios are those of the grid of Table~\ref{tab:params}, with the three values of $\upsilon$ in place of the five values of $r$, which gives $4\times5\times3\times5\times3\times3\times3=8100$ scenarios per cell. Table~\ref{tab:capped} gives the share of scenarios in which the static rule is more than 5\% worse than the optimum. It is 1.7 to 4.5 times the share in the main model, and it grows with the cap. Since $\upsilon$ and $r$ are different parameters, this compares two different sets of scenarios, not the same scenarios under two models. Recovery by random unit steps lets annoyance stay high for longer than geometric decay does: geometric decay removes a fixed fraction of the level, which is a large amount when the level is high, whereas a unit step removes at most one unit per period, whatever the level. A higher cap lets the cost rise further. There is no empirical basis for either choice, which is why we use the cap-free model in the main text and why we do not report a single figure for how often the price of future annoyance matters.

\begin{table}[H]
\caption{Capped model with random recovery: share of scenarios in which the static rule is more than 5\% worse than the optimal rule (8100 scenarios per cell; parameters of Table~\ref{tab:params} with $\upsilon$ in place of $r$). The corresponding shares in the main model are 11.9\% and 9.8\%.\label{tab:capped}}
\begin{tabularx}{\textwidth}{p{4.2cm}CCC}
\toprule
\textbf{Which Questions Annoy} & \boldmath{$K=8$} & \boldmath{$K=16$} & \boldmath{$K=64$}\\
\midrule
Unneeded questions & 20.6\% & 27.5\% & 34.7\%\\
Every question & 18.7\% & 29.3\% & 43.9\%\\
\bottomrule
\end{tabularx}
\end{table}

\section{Numerical Checks}\label{sec:checks}

\textit{Grid refinement.} To check the discretization of Section~\ref{sec:method} we solved all 13,500 scenarios of the main variant again on $961$ points. The optimal cost changed by at most $0.47\%$ and the excess cost of the static rule by at most $1.5$ percentage points, with the largest changes at high retention, where the grid spacing is largest. The static rule is optimal in $71.3\%$ of scenarios on the coarse grid and in $71.2\%$ on the fine one, and more than $5\%$ worse in $11.9\%$ on both; at each value of $r$ the two grids differ by at most $0.2$ percentage points. Under any of the classifications we use, at most 27 of the 13,500 scenarios change class. For the other three variants we repeated the comparison on every seventh scenario ($1929$ per variant). The shares of scenarios in which the static rule is optimal, more than $5\%$ worse, or more than $10\%$ worse differ between the two grids by at most $0.2$ percentage points, and at most 9 scenarios change class.

\textit{Theoretical results.} Table~\ref{tab:checks} lists the numerical checks of the theoretical results. Random instances draw the parameters at random; grid scenarios are those of Section~\ref{sec:method}. Except for the check of Equation~\eqref{eq:miscal}, these checks are made on the discretized MDP of Section~\ref{sec:method}, so they test the discretized model rather than the continuous one to which the theorems refer. The README file in the ancillary files names the script for each check. Lock-out under the lock-out condition, Equation~\eqref{eq:lockout}, also appears in the full simulations of the learner (Section~\ref{sub_sec:learning}, Figure~\ref{fig:learning}(b)).

\begin{table}[H]
\caption{Numerical checks of the theoretical results. ``Violations'': instances in which the stated property failed.\label{tab:checks}}
\begin{tabularx}{\textwidth}{>{\raggedright\arraybackslash}p{4.8cm}>{\raggedright\arraybackslash}p{3.0cm}L}
\toprule
\textbf{Result Checked} & \textbf{Instances} & \textbf{Violations}\\
\midrule
$W$ nondecreasing, $\lambda\ge0$ (Lemma~\ref{lem:monotone}, Prop.~\ref{prop:threshold}) & 6200 random, five cost shapes; 54,000 grid & 0\\
Identity of Prop.~\ref{prop:pdl}, Eq.~\eqref{eq:pdl} & same & 0; largest error $5\times10^{-13}$\\
$W$ concave, linear cost (Thm.~\ref{thm:concave}(a)) & 2500 random, 2--4 signals & 0\\
Cutoff form under Thm.~\ref{thm:mono}(c) & 2123 signals in these & 0\\
Lower bound on threshold slope (Thm.~\ref{thm:mono}(a)) & 6198 random, common $q$ & 0; smallest slope-to-bound ratio $1.004$ (nearly attained)\\
Induction hypothesis of Thm.~\ref{thm:mono}, every stage of value iteration & 84 random, 400 stages each & 0\\
Monotone thresholds under Thm.~\ref{thm:mono}(b) & 8202 of 10,587 random & 0; of the other 2385, 471 are non-monotone\\
No question above the stopping level, $r=1$ (Prop.~\ref{prop:budget}(c)) & 500 random & 0\\
Eq.~\eqref{eq:miscal} against direct evaluation & 5000 random belief--truth pairs & 0; largest difference $4\times10^{-17}$; positive excess in 34\%\\
\bottomrule
\end{tabularx}
\end{table}

\textit{Cutoff form.} Table~\ref{tab:cutoff} reports a search for violations of the cutoff form at high retention, the evidence for Conjecture~\ref{conj:cutoff} summarized after its statement. A separate search on a finer grid (700 instances, $r\in[0.9,0.985]$) found three violations, all with unrestricted $q_s$; one of them is Example~\ref{ex:counter}.

\begin{table}[H]
\caption{Search for violations of the cutoff form with linear cost, two to four signals, and retention $r$ between 0.85 and 0.985. ``Not cutoff'': the optimal rule is not of cutoff form for some signal. ``Not monotone'': some threshold is not monotone in the level.\label{tab:cutoff}}
\begin{tabularx}{\textwidth}{p{5cm}CCC}
\toprule
\textbf{Annoyance Probabilities} & \textbf{Instances} & \textbf{Not Cutoff} & \textbf{Not Monotone}\\
\midrule
$q_s$ constant across signals & 3175 & 0 & 0\\
$q_s$ decreasing in $m_s$ & 4529 & 0 & 1026\\
$q_s$ unrestricted & 3688 & 23 & 717\\
\bottomrule
\end{tabularx}
\end{table}

The first row is covered by Theorem~\ref{thm:mono}(a). The second row is consistent with Conjecture~\ref{conj:cutoff}: when $q_s$ decreases in $m_s$, thresholds can decrease locally, but only at levels where the signal is not asked. Conjecture~\ref{conj:cutoff} is stated for linear cost only, and the restriction matters. In random instances with other cost shapes, the optimal rule was not of cutoff form in 1 of 700 instances with a concave cost and in 44 of 700 with a step cost, and in none with convex or late-rising cost. With the late-rising cost of Section~\ref{sec:method}, 3 of the 13,500 scenarios of the grid have an optimal rule that is not of cutoff form, although only unneeded questions annoy.

\section{Notation}\label{app:notation}

Table~\ref{tab:notation} lists the main symbols. Symbols used only inside one proof are defined there.

\begin{table}[H]
\caption{Main symbols, their meaning, and where they are introduced.\label{tab:notation}}
\begin{tabularx}{\textwidth}{p{2.2cm}Lp{2.6cm}}
\toprule
\textbf{Symbol} & \textbf{Meaning} & \textbf{Introduced}\\
\midrule
$p$ & prevalence: share of requests that are ambiguous & Section~\ref{sec:model}\\
$s$, $S$, $P_s$ & signal (detector output), set of signals, probability of signal $s$ & Section~\ref{sec:model}\\
$f$, $n$ & false-alarm rate and miss rate of the detector & Section~\ref{sec:model}\\
$p_s$ & probability that a task is ambiguous, given signal $s$ & Section~\ref{sec:model}\\
$G$ & gain in success from asking on an ambiguous task & Section~\ref{sec:model}\\
$m_s$ & expected loss of assuming under signal $s$ & Equation~\eqref{eq:loss}\\
$a$, $\bar a$ & annoyance level; its largest possible value $r/(1-r)$ & Section~\ref{sec:model}\\
$r$ & retention: share of annoyance that remains after a task & Section~\ref{sec:model}\\
$\up$, $\dn$ & next annoyance level after an annoying question (up) or otherwise (down) & Section~\ref{sec:model}\\
$\xi_t$ & indicator that the question at time $t$ raised annoyance & Section~\ref{sec:model}\\
$q_s$ & probability that a question asked under signal $s$ raises annoyance & Section~\ref{sec:model}\\
$c(a)$, $c_0$, $\theta$ & cost of a question; base cost; user's cost multiplier & Section~\ref{sec:model}\\
$\varphi$, $\gamma$ & amplification of cost by annoyance; its growth rate in the linear case & Section~\ref{sec:model}\\
$\kappa$ & $c_0\theta$, cost of a question at rest without $\sigma$ & Theorem~\ref{thm:concave}\\
$\sigma$ & scrutiny penalty: fixed extra cost of a question & Section~\ref{sec:model}\\
$\beta$ & discount factor & Section~\ref{sec:model}\\
$W$, $J_\pi$ & optimal expected discounted cost; cost of rule $\pi$ & Section~\ref{sec:model}\\
$\mathcal{T}$ & Bellman operator & Section~\ref{sec:structure}\\
$\lambda$, $\tau_s$ & price of future annoyance; threshold for asking & Proposition~\ref{prop:threshold}\\
$Q$ & cost of an action followed by optimal behavior & Proposition~\ref{prop:pdl}\\
$\bar\lambda$ & upper bound on $\lambda$ for linear cost & Corollary~\ref{cor:explicit}\\
$\bar q$, $q_{\mathrm{av}}$ & largest and average probability that a question annoys & Theorem~\ref{thm:mono}\\
$\pi$ & a rule (policy) & Proposition~\ref{prop:pdl}\\
$h$, $H$, $h^*$, $\theta_h$ & user type, set of types, true type, cost multiplier of type $h$ & Section~\ref{sec:learning}\\
$b$ & belief over types (the prior before any reaction) & Section~\ref{sec:learning}\\
$y$, $\rho_h$ & reaction to a question; probability of a negative reaction for type $h$ & Section~\ref{sec:learning}\\
$\Delta_t$ & per-period action gap of a learner & Theorem~\ref{thm:regret}\\
$\varepsilon$, $s^\circ$ & bounds on reaction probabilities; signal under which every type asks at rest & Assumption~\ref{ass:learn}\\
$\Gamma$ & largest distance between a wrong type's threshold and the true one & Theorem~\ref{thm:regret}\\
$\delta$, $O$ & least information per question against a wrong type; largest prior odds against the true type & Theorem~\ref{thm:regret}\\
$z_t$, $\nu_h$, $\delta_z$ & passive observation; its distribution for type $h$; least information per period against a wrong type & Proposition~\ref{prop:passive}\\
$\eta$ & strength of the passive observation in the simulations & Section~\ref{sub_sec:learning}\\
$w_a$ & effective multiplier $\theta(1+\gamma a)$ at level $a$ & Proposition~\ref{prop:ident}\\
$\zeta$ & steepness of the reaction model in the simulations & Section~\ref{sub_sec:learning}\\
$\omega_t$ & work-state factor in the timing extension & Section~\ref{sec:discussion}\\
$K$, $\upsilon$ & cap and recovery probability of the capped model & Appendix~\ref{app:capped}\\
\bottomrule
\end{tabularx}
\end{table}


\bibliographystyle{unsrtnat}
\bibliography{ref}

\end{document}